\documentclass[11pt]{article}

\usepackage[preprint]{acl}   

\usepackage{times}
\usepackage{latexsym}
\usepackage{amssymb}
\usepackage[T1]{fontenc}
\usepackage{fontawesome5}

\usepackage[utf8]{inputenc}
\usepackage{amsmath}
\usepackage{booktabs}
\usepackage{multirow}
\usepackage{placeins}
\usepackage{microtype}

\usepackage{inconsolata}

\usepackage{graphicx}
   \usepackage{tikz}
   \usetikzlibrary{arrows.meta,positioning,fit,calc}
  
\usepackage{comment}

\usepackage{xcolor}
\usepackage{fvextra}                      
\usepackage[breakable,skins]{tcolorbox}   

\definecolor{promptframe}{HTML}{3B5B7A}
\definecolor{promptback}{HTML}{F6F8FA}
\definecolor{promptph}{HTML}{B03A2E}
\usepackage{xspace} 
\newcommand{\panta}{Panta\xspace}

\newcommand{\repolink}[3]{#1 & \href{#2}{#3}}

\newtcolorbox[auto counter]{promptbox}[3][]{%
  enhanced, breakable, colback=promptback, colframe=promptframe,
  boxrule=0.5pt, arc=2pt, left=6pt, right=6pt, top=4pt, bottom=4pt,
  fonttitle=\bfseries\small, coltitle=white,
  title={Prompt~\thetcbcounter: #2}, label={#3}, #1}

\fvset{fontsize=\footnotesize, breaklines=true, breakautoindent=true,
       breakindent=0pt, breaksymbolleft={}, commandchars=\\\|\^}

\title{FRAAC-v2: An Open Speech-Enabled French Multimodal LLM and Dataset for Pictogram-Based AAC}

\author{
  Alexandre \textsc{Audibert} \qquad François \textsc{Portet} \\
  Univ. Grenoble Alpes, CNRS, Grenoble INP, LIG, 38000 Grenoble, France \\
  \texttt{\{alexandre.audibert, francois.portet\}@univ-grenoble-alpes.fr} \\[4pt]
  {\normalfont\small
  \begin{tabular}{@{}c@{\hspace{0.4em}}l@{}}
    \repolink{\faGithub}{https://github.com/audibert-alexandre-fra/panta_gen}{Model code} \\
    \repolink{\faGithub}{https://github.com/audibert-alexandre-fra/panta_llm_picto_to_text}{RAPS} \\
    \repolink{\faGithub}{https://github.com/audibert-alexandre-fra/panta_audio_preprocessing}{Audio pipeline} \\
    \repolink{\faGithub}{https://github.com/audibert-alexandre-fra/panta_ft_bicodec}{Audio tokenizer FT} \\
    \repolink{\faGithub}{https://github.com/audibert-alexandre-fra/panta_picto_filter}{Filtering} \\
    \repolink{\faDatabase}{https://huggingface.co/datasets/PantagrueLLM/aligned-text-picto}{Text--pictogram dataset} \\
    \repolink{\faDatabase}{https://huggingface.co/datasets/PantagrueLLM/instruct-picto-audio-text}{Instruction dataset} \\
    \repolink{\faCube}{https://huggingface.co/PantagrueLLM/panta-gen-sft}{Model weights SFT} \\
    \repolink{\faCube}{https://huggingface.co/PantagrueLLM/panta-gen-grpo}{Model weights GRPO} \\
  \end{tabular}}
}

\begin{document}
\maketitle
\begin{abstract}
Pictogram-based Augmentative and Alternative Communication (AAC) supports people with complex communication needs, yet open models and datasets for French remain scarce.
Our previous work, FRAAC, showed that RAPS, which combines rule-based methods with LLMs, produces text-pictogram annotations close to human ones.
However, its main pre-training corpus and model could not be released due to licensing restrictions, and the model could not take speech as input.
In this work, we address both limitations. We build a new training corpus of about 1.9 million examples from openly licensed sources and train \panta, a fully open-source multimodal model that translates between speech, text and pictograms and answers questions asked in any of these modalities.
Finally, to further improve pictogram generation quality, we investigate a reinforcement learning approach for both speech and pictogram generation, and show that it yields improvements in both cases.
The resulting model matches our previous model on text-to-pictogram generation while being trained on open data only, outperforms it on pictogram-to-text translation, and generates pictograms from speech almost as well as from text.
\end{abstract}

\section{Introduction}
\label{sec:intro}
Augmentative and Alternative Communication (AAC) refers to tools and strategies that help people with complex communication needs, such as those related to intellectual disability, or acquired conditions like post-stroke aphasia \cite{Beukelman_book_2020}. 
AAC widely relies on pictograms, visual representations of concepts that support both language production and comprehension.
While multimodal large language models (MLLMs) can process or generate text, images, and speech \cite{qwentwo}, they still do not support pictogram-based communication \cite{FRAAC}.
Doing so would enable automatic translation between pictograms and conventional language, facilitating interactions between AAC users and non-AAC users and helping bridge the digital divide.
In our previous work, FRAAC~\cite{FRAAC}, we showed that training an LLM on synthetic data generated by RAPS~\cite{FRAAC} achieves performance comparable to training on human annotations, and outperforms rule-based approaches.
However, this work has several limitations:
\begin{enumerate}
    \item The model was trained on private data. As a result, it could not be released as open source, and only 20\% of the training data was made publicly available.
    \item The model cannot process speech as an input modality. This is a significant limitation, as it prevents the model from addressing the other most common pictogram-related task: speech-to-pictogram translation.
    \item We did not explore reinforcement learning (RL) approaches, which we believe could be a key component for improving both speech and pictogram generation.
\end{enumerate}

To address these limitations, our contributions can be summarized as follows:
\begin{enumerate}
    \item We build a fully open-source dataset of 1.9 million aligned pictogram--text pairs.
    \item By adding a speech encoder, we introduce the first model able to take pictograms, speech, and text as input. This model can perform both transcription and question answering.
    \item Compared to our previous model, we add a post-training stage based on GRPO~\cite{grpo} to improve both speech and pictogram generation.
\end{enumerate}

Our experiments show that \panta-v3, trained on open data only, is ranked on par with our previous model for text-to-pictogram generation before GRPO, and above it after GRPO; that it obtains the best pictogram-to-text translation scores on two corpora; that it generates pictograms from speech almost as well as from text; and that adding pictogram and instruction-following abilities does not degrade its speech recognition, which performs on par with Whisper-large-v3 with fewer hallucinations.
The rest of the paper is organized as follows: Section~\ref{sec:related} reviews related work, Section~\ref{sec:model} describes \panta{} and its training, Section~\ref{sec:datasets} our datasets, and Section~\ref{sec:results} our results.

\section{Related Work}
\label{sec:related}

Researchers have addressed AAC using deep learning in several ways. 
Neural work on AAC first focused on next-pictogram prediction, suggesting the next symbol in a sentence under construction \cite{pictobert, perreira}.
Text-to-pictogram translation is a widely studied task
\cite{macaire2025overview}, with rule-based systems for Dutch, English, Spanish, and French \cite{vandeghinste2017translating, sevens2015extending,
sevens2018words, norre2021extending, pictoeduca, dataset_cecile}.
Rule-based systems rely on linguistic pipelines combining tokenization, lemmatization, part-of-speech tagging or parsing, named entity recognition, and in some cases word sense disambiguation, and remain strong baselines.
In the ImageCLEFtoPicto shared task \cite{macaire2025overview}, a fine-tuned T5-large \cite{T5} obtained the best results, but it was trained on rule-generated data and evaluated against rule-based annotations \cite{Hjuler2025-pr}, so its scores also mainly reflect agreement with the pre-defined grammar.
FRAAC~\cite{FRAAC} builds a large synthetic corpus of aligned text and pictograms with RAPS, and trains on it a multimodal model that takes text or pictogram sequences as input and outputs text, pictogram sequences and speech.

\paragraph{Multimodal LLMs with speech.}
A common way to extend an LLM to new modalities is to connect a pre-trained encoder to its embedding space through a lightweight adapter, as done for images~\cite{LLava, flamingo} and for speech, where the Whisper encoder is a frequent choice~\cite{voxtralMini}.
For speech output, recent models generate discrete audio tokens either directly with the LLM~\cite{mini-omni, mini-omni2, moshi} or with a dedicated decoder conditioned on the hidden states of the LLM, as in the Thinker-Talker architecture~\cite{qwen-omni-3}.
\panta{} follows the latter design, and extends it with a pictogram encoder and a pictogram decoder.

\paragraph{Reinforcement learning for generation.}
GRPO~\cite{grpo} removes the value model of PPO by normalizing the rewards within a group of samples generated for the same prompt.
It has recently been applied to speech generation, with rewards derived from an ASR model, speaker similarity or predicted quality scores~\cite{liu2025grpotts, sun2025f5r}.
To our knowledge, it has not been applied to pictogram generation, for which no reliable reference-free metric exists~\cite{FRAAC}; we address this with back-translation rewards (Section~\ref{sec:training}).


\section{Model}
\label{sec:model}
\usetikzlibrary{arrows.meta, calc}
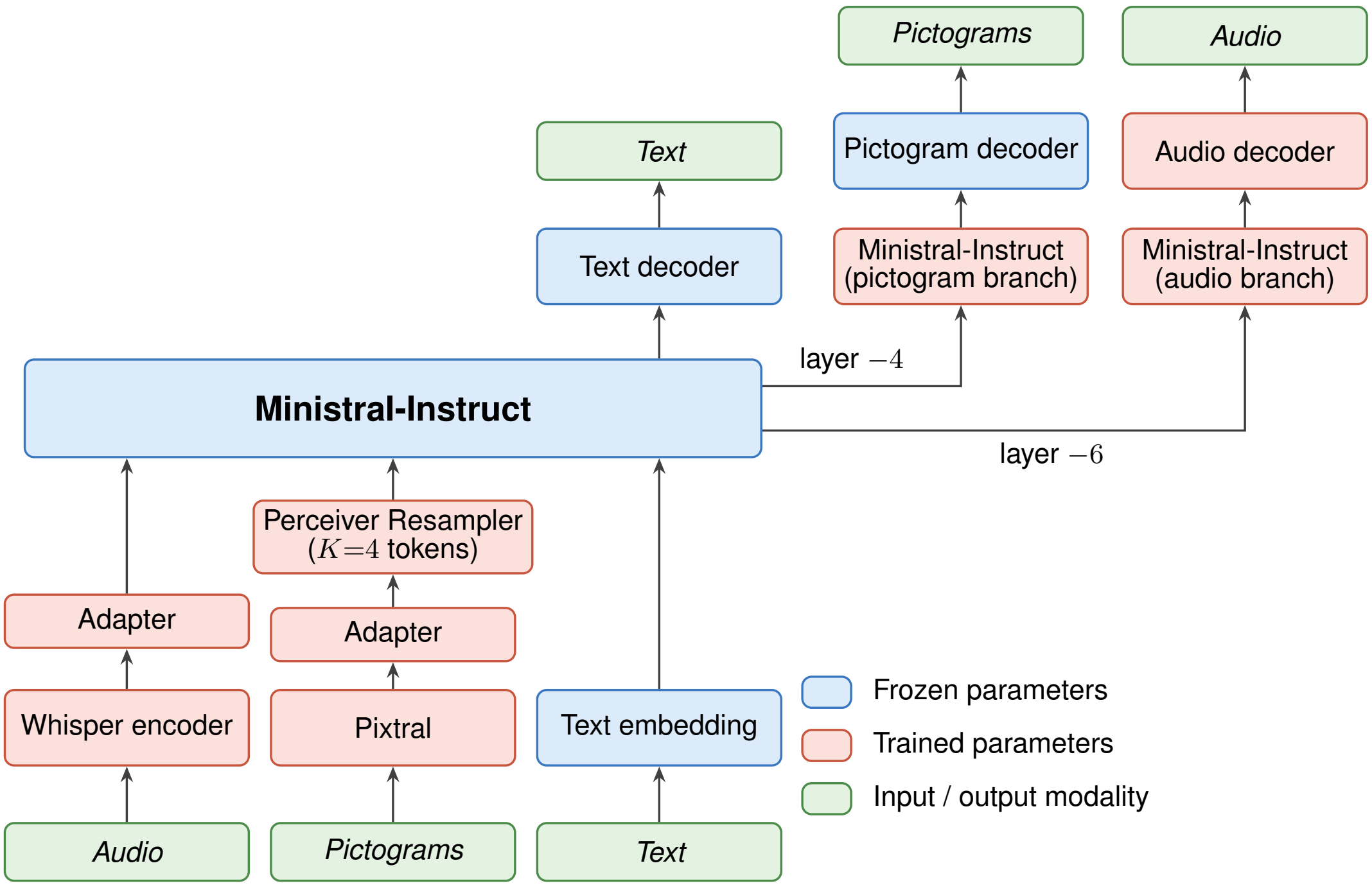
\begin{figure*}[t]
\centering
\resizebox{0.9\textwidth}{!}{%
\definecolor{frozenfill}{HTML}{DCEBFA}\definecolor{frozendraw}{HTML}{3B78C2}
\definecolor{trainfill}{HTML}{FBE0DC}\definecolor{traindraw}{HTML}{C8553D}
\definecolor{iofill}{HTML}{E3F2E1}\definecolor{iodraw}{HTML}{4C8C4A}
\begin{tikzpicture}[
    font=\sffamily\small,
    >={Stealth[length=5pt,width=4pt]},
    box/.style={rectangle, rounded corners=3pt, line width=0.7pt, align=center,
                minimum height=0.85cm, minimum width=2.75cm, inner sep=3pt},
    frozen/.style={box, fill=frozenfill, draw=frozendraw},
    trained/.style={box, fill=trainfill, draw=traindraw},
    io/.style={box, fill=iofill, draw=iodraw, minimum height=0.65cm, font=\sffamily\small\itshape},
    small/.style={minimum height=0.6cm},
    arr/.style={->, line width=0.7pt, draw=black!75},
]
\node[io] (inA) at (0,0)   {Audio};
\node[io] (inP) at (3,0)   {Pictograms};
\node[io] (inT) at (6,0)   {Text};

\node[trained] (whisper) at (0,1.4)  {Whisper encoder};
\node[trained] (pixtral) at (3,1.4)  {Pixtral};
\node[frozen]  (temb)    at (6,1.4)  {Text embedding};

\node[trained, small] (adA)  at (0,2.6) {Adapter};
\node[trained, small] (adP)  at (3,2.45) {Adapter};
\node[trained, minimum height=0.75cm] (pool) at (3,3.55) {Perceiver Resampler\\[-1pt]\footnotesize($K{=}4$ tokens)};

\node[frozen, minimum height=1.1cm, minimum width=8.3cm, font=\sffamily\normalsize\bfseries]
      (llm) at (3,5.0) {Ministral-Instruct};

\draw[arr] (inA) -- (whisper);  \draw[arr] (whisper) -- (adA);
\draw[arr] (adA) -- (adA |- llm.south);
\draw[arr] (inP) -- (pixtral);  \draw[arr] (pixtral) -- (adP);
\draw[arr] (adP) -- (pool);     \draw[arr] (pool) -- (pool |- llm.south);
\draw[arr] (inT) -- (temb);     \draw[arr] (temb) -- (temb |- llm.south);

\node[frozen] (decT) at (6,6.6) {Text decoder};
\node[io]     (outT) at (6,7.9) {Text};
\draw[arr] (decT |- llm.north) -- (decT);
\draw[arr] (decT) -- (outT);

\node[trained] (llmP) at (9.4,6.6)  {Ministral-Instruct\\[-1pt]\footnotesize(pictogram branch)};
\node[frozen]  (decP) at (9.4,7.9)  {Pictogram decoder};
\node[io]      (outP) at (9.4,9.2)  {Pictograms};
\draw[arr] (llm.east |- 0,5.25) -- node[above, font=\sffamily\footnotesize, pos=0.45] {layer $-4$}
           (9.4,5.25) -- (llmP.south);
\draw[arr] (llmP) -- (decP);
\draw[arr] (decP) -- (outP);

\node[trained] (llmA) at (12.6,6.6) {Ministral-Instruct\\[-1pt]\footnotesize(audio branch)};
\node[trained] (decA) at (12.6,7.9) {Audio decoder};
\node[io]      (outA) at (12.6,9.2) {Audio};
\draw[arr] (llm.east |- 0,4.75) -- node[below, font=\sffamily\footnotesize, pos=0.6] {layer $-6$}
           (12.6,4.75) -- (llmA.south);
\draw[arr] (llmA) -- (decA);
\draw[arr] (decA) -- (outA);

\begin{scope}[shift={(7.6,0.9)}, every node/.style={font=\sffamily\footnotesize, anchor=west}]
  \node[frozen,  minimum width=0.55cm, minimum height=0.35cm] (l1) at (0,0.9)  {};
  \node at ($(l1.east)+(0.1,0)$) {Frozen parameters};
  \node[trained, minimum width=0.55cm, minimum height=0.35cm] (l2) at (0,0.3) {};
  \node at ($(l2.east)+(0.1,0)$) {Trained parameters};
  \node[io,      minimum width=0.55cm, minimum height=0.35cm] (l3) at (0,-0.3) {};
  \node at ($(l3.east)+(0.1,0)$) {Input / output modality};
\end{scope}
\end{tikzpicture}
}
\caption{Architecture of the model. Blue blocks are frozen, red blocks are trained, and green blocks are the input and output modalities.}
\label{fig:model}
\end{figure*}
This section introduces our notation, the architecture of \panta{} (Section~\ref{sec:architecture}) and its three training stages (Section~\ref{sec:training}).

\paragraph{Notation.}
Each example consists of an instruction prompt $\pi$ and an input sequence $I = (i_1, \ldots, i_N)$ in a single modality $m \in \mathcal{M} = \{X, P, S\}$, where $X$ denotes text, $P$ pictograms and $S$ speech.
The model answers in the three modalities at once: for each $m \in \mathcal{M}$, it generates an output sequence $O^{m} = (o^{m}_1, \ldots, o^{m}_{T_m})$.
We denote by $d$ the hidden dimension of the LLM backbone, into which all modalities are projected, and by $\mathbf{H}^{(\ell)}$ its hidden states at layer $\ell$, where negative indices count from the last layer.

\subsection{Architecture}
\label{sec:architecture}
As in FRAAC~\cite{FRAAC}, \panta{} follows the Thinker-Talker architecture~\cite{qwen-omni-3}: a pre-trained vision-language model, Ministral-3-8B-Instruct~\cite{ministral3}, processes the input and generates the text answer, and a dedicated decoder generates each of the other output modalities from its hidden states (Figure~\ref{fig:model}). Table~\ref{tab:components} in Appendix~\ref{app:components} lists the components and their sizes.

\paragraph{Encoders.}
Speech is encoded by the Whisper encoder part~\cite{Whisper}, followed by an adapter that projects its outputs into the embedding space of the backbone. Each pictogram image is encoded by Pixtral, the vision encoder of Ministral-3, followed by an adapter and a Perceiver Resampler~\cite{flamingo} that compresses its patch embeddings into $K = 4$ tokens. Text is embedded with the embedding layer of the backbone.

\paragraph{Decoders.}
Text is generated by the backbone itself. The pictogram and speech decoders are autoregressive transformers initialized from the weights of the backbone. Each of them receives as a prefix the hidden states of the text answer generated by the backbone, taken at layer $-4$ for the pictogram decoder and at layer $-6$ for the speech decoder. The pictogram decoder generates ARASAAC pictogram identifiers, and the speech decoder generates the semantic tokens of the BiCodec tokenizer~\cite{sparktts}, which the BiCodec decoder converts into a waveform. The speech decoder is also conditioned on the BiCodec global tokens.

\subsection{Training}
\label{sec:training}
\panta{} is trained in three stages: (1)~\emph{modality alignment}, which connects the new modalities to the frozen backbone; (2)~\emph{multi-task instruction tuning}, which preserves the transcription abilities and adds question answering in all modalities; and (3)~\emph{GRPO post-training}, which improves the speech and pictogram outputs. The backbone is frozen during Stages~1 and~3 and fully fine-tuned during Stage~2. Hyperparameters are given in Appendix~\ref{sec:implementation}.

\subsubsection{Stage 1: Modality Alignment}
Following standard practice for multimodal models~\cite{mini-omni}, the first stage aligns the new modalities with the backbone, which is kept frozen so that \panta{} preserves its text instruction-following abilities. Each new component is trained separately on a transcription task: the speech encoder on speech-to-text, the pictogram encoder on pictogram-to-text, the pictogram decoder on text-to-pictogram, and the speech decoder on text-to-speech. The two encoders are trained in two steps: first, only the randomly initialized modules are trained (the adapter for speech, the adapter and the Perceiver Resampler for pictograms); then, Pixtral and the last 12 layers of Whisper are unfrozen and updated together with the adapters.

Each task uses a fixed prompt $\pi$ asking the model to translate the input into the target modality, without a system prompt. Since the backbone is frozen, these fixed prompts do not affect its ability to follow varied instructions.

\paragraph{Training objectives.}
All objectives are token-level cross-entropy losses. Tasks with a text target (speech-to-text and pictogram-to-text) use the standard language modeling loss:
\begin{equation}
    \mathcal{L}_X = -\sum_{t=1}^{T_X} \log p\big(o^{X}_t \mid o^{X}_{<t}, \pi, I\big).
    \label{eq:loss_text}
\end{equation}
The pictogram decoder is conditioned on the hidden states $\mathbf{H}^{(-4)}$ of the text answer:
\begin{equation}
    \mathcal{L}_P = -\sum_{t=1}^{T_P} \log p\big(o^{P}_t \mid o^{P}_{<t}, \mathbf{H}^{(-4)}\big).
    \label{eq:loss_picto}
\end{equation}
The speech decoder is conditioned on the hidden states $\mathbf{H}^{(-6)}$ and on the speaker global tokens $\mathbf{s}$ obtained by applying the BiCodec tokenizer to the speech input:
\begin{equation}
    \mathcal{L}_S = -\sum_{t=1}^{T_S} \log p\big(o^{S}_t \mid o^{S}_{<t}, \mathbf{H}^{(-6)}, \mathbf{s}\big).
    \label{eq:loss_speech}
\end{equation}

\subsubsection{Stage 2: Multi-Task Instruction Tuning}
The second stage combines the four transcription tasks of Stage~1 with three question answering tasks from our instruction dataset, where the question is asked in text, pictograms or speech and answered in the three modalities, for a total of seven tasks. Unlike Stage~1, each example starts with a system prompt asking the model to answer in a style suited to AAC users, followed by a prompt indicating the modality of the question. The encoders are frozen, while the backbone, the two decoders and the input adapters are fine-tuned; training the adapters in this stage proved essential for speech input. The training loss is the weighted mean of the three losses:
\begin{equation}
    \mathcal{L} = \frac{\lambda_X \mathcal{L}_X + \lambda_P \mathcal{L}_P + \lambda_S \mathcal{L}_S}{\lambda_X + \lambda_P + \lambda_S},
    \label{eq:loss_instruct}
\end{equation}
where $\lambda_X$, $\lambda_P$ and $\lambda_S$ are hyperparameters.

\paragraph{Batching strategies.}
Since the seven tasks share most of their parameters, we compare three ways of combining them:
\begin{itemize}
    \item \textsc{Task-Batch}: each batch contains a single task, and tasks alternate across batches;
    \item \textsc{Mixed-Batch}: each batch mixes all tasks;
    \item \textsc{Mixed-Batch-Frozen}: as \textsc{Mixed-Batch}, but the backbone layers below layer $-4$ are frozen, so that only the last four layers of the backbone and the output decoders are trained.
\end{itemize}
We compare them with the validation loss of each task (search grids in Appendix~\ref{app:grids}).
\textsc{Mixed-Batch-Frozen} obtains the lowest loss on the transcription tasks, but fails to learn the question answering tasks: updating the lower layers of the backbone is therefore necessary for question answering.
\textsc{Task-Batch} and \textsc{Mixed-Batch} obtain close validation losses on all tasks.
We retain \textsc{Mixed-Batch} for the final model, although \textsc{Task-Batch} would likely perform similarly.

\subsubsection{Stage 3: GRPO Post-Training}
Unlike FRAAC, we further improve the speech and pictogram outputs with Group Relative Policy Optimization (GRPO)~\cite{grpo}. We run GRPO separately on the pictogram decoder and on the speech decoder; in each run, only the corresponding decoder is updated, on both transcription and question answering examples. For each prompt, GRPO samples a group of $G$ outputs $\{o^{(1)}, \ldots, o^{(G)}\}$, and each output $o^{(i)}$ is scored by $K$ rewards $r^{(i)}_1, \ldots, r^{(i)}_K$. Since the rewards have different scales, each one is first normalized within the group:
\begin{equation}
    A^{(i)}_k = \frac{r^{(i)}_k - \operatorname{mean}_j\big(r^{(j)}_k\big)}{\operatorname{std}_j\big(r^{(j)}_k\big) + \epsilon},
    \label{eq:adv_k}
\end{equation}
and the advantage of $o^{(i)}$ is their weighted mean:
\begin{equation}
    A^{(i)} = \frac{\sum_{k=1}^{K} w_k A^{(i)}_k}{\sum_{k=1}^{K} w_k}.
    \label{eq:adv}
\end{equation}

\paragraph{Speech rewards.}
We use three standard rewards: the negative word error rate $r_{\text{WER}}$ of the generated speech, transcribed by Whisper \cite{Whisper}; the speaker similarity $r_{\text{spk}}$ with the reference voice, computed with ECAPA-TDNN~\cite{Ecapa}; and the mean opinion score $r_{\text{MOS}}$ predicted by UTMOS-v2~\cite{utmosv2}.

\paragraph{Pictogram rewards.}
As no standard metric evaluates pictogram sequences reliably~\cite{FRAAC}, we reward them by back-translation: a good pictogram sequence should allow the text it conveys to be recovered. Let $X = (x_1, \ldots, x_L)$ be the text answer generated by the backbone and $P$ a pictogram sequence sampled by the decoder. The reconstruction reward is the average log-likelihood of $X$ given a representation $\rho(P)$ of the pictogram sequence, computed with teacher forcing by a frozen copy $p_{\bar\theta}$ of \panta{} after Stage~2 (Figure~\ref{fig:grpo_rewards}):
\begin{equation}
    r_{\text{BT}} = \frac{1}{L} \sum_{j=1}^{L} \log p_{\bar\theta}\big(x_j \mid x_{<j}, \rho(P)\big).
    \label{eq:r_bt}
\end{equation}
We propose three variants of this reward. In the \emph{visual} variant ($r_{\text{BT}}^{\text{vis}}$), $\rho(P)$ is the sequence of pictogram images. In the \emph{gloss} variant ($r_{\text{BT}}^{\text{gloss}}$), each pictogram is replaced by a textual gloss: its visual description from RAPS for nouns, verbs and adjectives, and its lemma otherwise. In the \emph{min} variant, both rewards are computed and normalized as in Equation~\ref{eq:adv_k}, giving the advantages $A^{\text{vis}}$ and $A^{\text{gloss}}$. The reconstruction advantage is then their minimum, renormalized within the group:
\begin{equation}
    A^{(i)}_{\text{BT}} = \operatorname{norm}_G\Big(\min\big(A^{\text{vis},(i)}, A^{\text{gloss},(i)}\big)\Big),
    \label{eq:adv_min}
\end{equation}
where $\operatorname{norm}_G$ denotes the group normalization of Equation~\ref{eq:adv_k}. A sequence is thus favored only if it improves both reconstructions, rather than one at the expense of the other.
The reconstruction reward can be increased simply by adding pictograms, which makes the sequences harder to read. We therefore regularize it with a length reward $r_{\text{len}} = -\max\big(|P|,\ 0.4\,|X|_w\big)$, where $|X|_w$ is the number of words of $X$: below this floor, shorter sequences receive no additional reward, so that the decoder is not pushed to drop meaningful pictograms. Each GRPO run on the pictogram decoder combines one variant of $r_{\text{BT}}$ with $r_{\text{len}}$ ($K = 2$ in Equation~\ref{eq:adv}).

\usetikzlibrary{calc, positioning, fit, backgrounds}
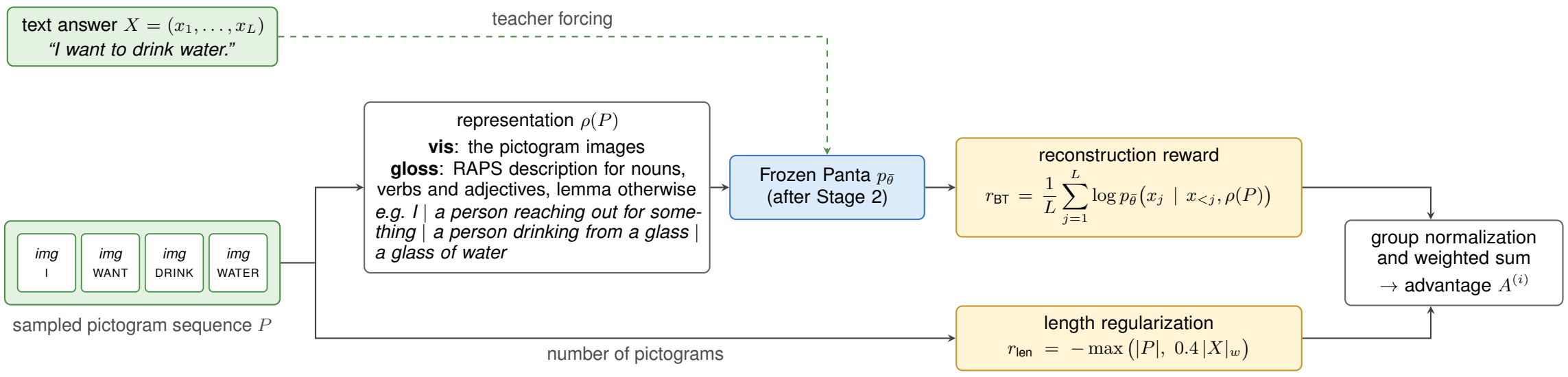
\begin{figure*}[t]
\centering
\resizebox{0.95\textwidth}{!}{%
\definecolor{frozenfill}{HTML}{DCEBFA}\definecolor{frozendraw}{HTML}{3B78C2}
\definecolor{iofill}{HTML}{E3F2E1}\definecolor{iodraw}{HTML}{4C8C4A}
\definecolor{rewfill}{HTML}{FFF4D6}\definecolor{rewdraw}{HTML}{C9962B}
\begin{tikzpicture}[
    font=\sffamily\small,
    >=stealth,
    box/.style={rectangle, rounded corners=3pt, line width=0.7pt, align=center, inner sep=5pt},
    frozen/.style={box, fill=frozenfill, draw=frozendraw, minimum height=1.1cm},
    data/.style={box, fill=iofill, draw=iodraw},
    op/.style={box, fill=white, draw=black!60, minimum height=1.1cm},
    reward/.style={box, fill=rewfill, draw=rewdraw, minimum height=1.0cm},
    picto/.style={rectangle, rounded corners=2pt, draw=iodraw, line width=0.6pt, fill=white,
                  minimum width=1.0cm, minimum height=1.0cm, font=\sffamily\scriptsize, align=center},
    arr/.style={->, line width=0.7pt, draw=black!75},
    tf/.style={->, line width=0.7pt, draw=iodraw, dashed},
    lab/.style={font=\sffamily\footnotesize, text=black!70},
]
\node[picto] (p1) at (-1.65,0) {\textit{img}\\[1pt]\textsc{i}};
\node[picto] (p2) at (-0.55,0) {\textit{img}\\[1pt]\textsc{want}};
\node[picto] (p3) at ( 0.55,0) {\textit{img}\\[1pt]\textsc{drink}};
\node[picto] (p4) at ( 1.65,0) {\textit{img}\\[1pt]\textsc{water}};
\begin{scope}[on background layer]
  \node[data, fit=(p1)(p4), inner sep=6pt] (P) {};
\end{scope}
\node[lab, below=0.08cm of P] {sampled pictogram sequence $P$};

\node[data, text width=4.3cm] (X) at (0,3.9)
     {text answer $X = (x_1,\ldots,x_L)$\\[2pt]\textit{``I want to drink water.''}};

\node[op, text width=5.6cm, align=left] (rho) at (6.8,1.3)
     {\centering representation $\rho(P)$\par\smallskip
      \footnotesize
      \textbf{vis}: the pictogram images\\[1pt]
      \textbf{gloss}: RAPS description for nouns, verbs and adjectives, lemma otherwise\\[1pt]
      \textit{e.g.\ I $\mid$ a person reaching out for something $\mid$ a person drinking from a glass $\mid$ a glass of water}};

\node[frozen, text width=3.0cm] (scorer) at (11.8,1.3)
     {Frozen \panta{} $p_{\bar\theta}$\\[1pt]\footnotesize (after Stage~2)};
\node[reward, text width=5.6cm] (rbt) at (17.0,1.3)
     {reconstruction reward\\[2pt]
      $r_{\text{BT}} = \dfrac{1}{L}\displaystyle\sum_{j=1}^{L} \log p_{\bar\theta}\big(x_j \mid x_{<j}, \rho(P)\big)$};

\node[reward, text width=5.6cm] (rlen) at (17.0,-1.3)
     {length regularization\\[2pt]$r_{\text{len}} = -\max\big(|P|,\ 0.4\,|X|_w\big)$};

\node[op, text width=3.4cm] (adv) at (22.6,0)
     {group normalization and weighted sum\\[2pt]$\rightarrow$ advantage $A^{(i)}$};

\coordinate (split) at ($(P.east)+(0.6,0)$);
\draw[arr] (P.east) -- (split) |- (rho.west);
\draw[arr] (split) |- node[lab, below, pos=0.75] {number of pictograms} (rlen.west);
\draw[arr] (rho) -- (scorer);
\draw[arr] (scorer) -- (rbt);
\draw[tf] (X.east) -| node[lab, pos=0.25, above] {teacher forcing} (scorer.north);
\draw[arr] (rbt.east) -| ($(adv.north)+(-0.4,0)$);
\draw[arr] (rlen.east) -| ($(adv.south)+(-0.4,0)$);
\end{tikzpicture}%
}
\caption{Rewards used to train the pictogram decoder with GRPO.The pictograms and glosses shown are illustrative.}
\label{fig:grpo_rewards}
\end{figure*}
\section{Datasets}
\label{sec:datasets}
\subsection{Aligned Text-Pictogram Data}
\label{sec:corpus}
\begin{table}[!h]
  \centering
  \small
  \setlength{\tabcolsep}{4pt}
  \begin{tabular}{lc}
    \hline
    \textbf{Version} & \textbf{Time (s)} \\
    \hline
    Rule based & $0.40$ \\
    RAPS & $2.52$ \\
    RAPS merge & 1.47 \\
    \panta{} & $\mathbf{0.10}$ \\
    \hline
  \end{tabular}
  \caption{Average annotation time per sentence, in seconds, of the rule-based system, RAPS with three sequential LLM calls, RAPS with the merged call (``RAPS merge'') and \panta{}. The rule-based system runs on CPU (2$\times$ Intel Xeon E5-2640 v3, 16 cores), the other systems on GPU (H100).}
  \label{tab:inference-time}
\end{table}

We build a new, openly licensed text-pictogram dataset using the synthetic annotation method introduced in \cite{FRAAC}, with one modification: in stage~3 of RAPS, the three sequential LLM calls (\textsc{Replace}, \textsc{Add} and \textsc{Remove}) are merged into a single call to \textit{gpt-oss-120b}~\cite{gptoss120b} combining the three prompts, which roughly halves the LLM inference time (Table~\ref{tab:inference-time}). We apply this pipeline to the following seven sources:

\begin{enumerate}
    \item \textbf{Gutenberg}~\cite{gutenberg}, a digital library of public-domain works, which contributes narrative and literary styles;
    \item \textbf{Vikidia}~\cite{vikidia}, a French encyclopedia for readers aged 8 to 13, which offers simplified explanations of a wide range of topics;
    \item \textbf{Cosmopedia}~\cite{cosmopedia}, a large collection of AI-generated educational content (textbooks, blog posts, stories and how-to articles), part of which targets younger audiences;
    \item \textbf{Tatoeba}\footnote{\url{https://tatoeba.org/fr/}}, a collaborative collection of short everyday sentences translated into many languages;
    \item \textbf{Wikipedia introductions}\footnote{\url{https://huggingface.co/datasets/wikimedia/wikipedia}}, the lead sections of French Wikipedia articles, which provide concise, general-knowledge definitions across a broad range of domains;
    \item \textbf{Wikilivres}\footnote{\url{https://huggingface.co/datasets/FrancophonIA/wikibooks}}, the French edition of Wikibooks, a collection of open textbooks and manuals that contributes instructional and procedural language;
    \item \textbf{Synthetic sentences}, generated with Qwen3-32B \cite{qwen3} to cover everyday communicative situations that are underrepresented in the other sources.
\end{enumerate}

The collected text is translated into French when needed, segmented into sentences, cleaned, deduplicated and filtered by an LLM judge to discard sentences unsuitable for pictogram-based representation (details in Appendix~\ref{app:data}). Table~\ref{tab:data-picto} gives the number of pairs per source; the whole corpus is released\footnote{\url{https://huggingface.co/datasets/PantagrueLLM/aligned-text-picto}}.
\begin{table}[!h]
\centering
\small
\begin{tabular}{lr}
\hline
\textbf{Dataset} & \textbf{\# Pairs} \\
\hline
Wikilivres   & 13\,180 \\
Gutenberg~\cite{gutenberg}      & 37\,050 \\
Single picto                    & 39\,874 \\
Vikidia~\cite{vikidia}          & 239\,834 \\
Wikipedia      & 290\,052 \\
Synthetic                       & 318\,848 \\
Tatoeba         & 471\,980 \\
Cosmopedia~\cite{cosmopedia}    & 520\,552 \\
\hline
\textbf{Total}                  & 1\,931\,370 \\
\hline
Propicto$^*$~\cite{dataset_cecile}    & 527\,544 \\
\hline
\end{tabular}
\caption{Number of text--pictogram pairs per source. $^*$Existing dataset, reported for comparison.}
\label{tab:data-picto}
\end{table}

\subsection{Text-Speech Dataset}

The purpose of this dataset is to provide cleaned text--speech pairs in which each example is spoken by a single voice. This constraint follows from the speech generation task: the model is trained to produce speech from text, and therefore has to predict not only the linguistic content but also the acoustic identity that carries it. When the speaker changes within a training example, that identity is no longer predictable from the input, and the model can only average over the variation it observes, which degrades the consistency of the generated voice.

We build this dataset with the processing pipeline introduced in \cite{FRAAC}, itself inspired by WhisperX~\cite{whisperx}, with two modifications. First, segment durations are bounded between 0.3 and 20\,s instead of 1 and 30\,s. Speech generation does not require long segments, and long targets increase the risk of degenerate outputs; for speech transcription, a larger share of short utterances better reflects the short conversational turns targeted by future speech-interaction work. Second, the filtering stage is now specific to each task, yielding a speech-to-text subset and a stricter text-to-speech subset. We apply this pipeline to the following four corpora, chosen for their complementarity in speakers, speech types and recording conditions:

\begin{enumerate}
    \item \textbf{MLS}~\cite{MLS}, the French portion of Multilingual LibriSpeech, which contributes clean read speech from audiobooks;
    \item \textbf{Audiocite}~\cite{audiocite}, a large collection of French audiobooks read by volunteers, which provides a large volume of clean read speech;
    \item \textbf{EPAC}~\cite{epac}, which adds broadcast speech from French radio archives;
    \item \textbf{YODAS2}~\cite{yodas}, which contributes in-the-wild YouTube recordings of varying quality; we use the five French shards (fr000, fr100--fr103) and treat them as a single dataset.
\end{enumerate}

The raw audio is segmented with voice activity detection and speaker diarization, transcribed by two ASR systems, and filtered according to the agreement between them, the speaking rate, the presence of music and, for text-to-speech, the predicted signal quality (details in Appendix~\ref{app:data}).
Out of 25.9k hours of segmented audio, the speech-to-text subset retains 12.2k hours (47.1\%) and the text-to-speech subset about 6.2k hours (23.8\%). The WER consistency criterion accounts for most of the removed data. Statistics are reported in Table~\ref{tab:data-speech} (Appendix~\ref{app:data}).

\subsection{Instruct Dataset}
\label{sec:instruct_dataset}

As in FRAAC~\citep{FRAAC}, the instruction dataset is fully synthetic: each question--answer pair is built in text, then converted into pictograms with RAPS and into speech with \textit{Voxtral}~\citep{voxtral}.
Questions come from two sources.
The first is generated from a taxonomy of 4 themes, 29 sub-themes and 3 age-based personas; in 5\% of the pairs, the assistant refers the user to a relevant interlocutor (doctor, parent, teacher) instead of answering.
The second mines about 260k candidate questions from our text--pictogram corpus (Section~\ref{sec:corpus}); \textit{Qwen3-32B}~\citep{qwen3} filters them, rewrites them into simple everyday sentences closer to those of AAC users, and generates the answers.
Each pair is then audited by three LLM judges (\textit{Qwen3-32B}, \textit{Mistral-Small-3.2-24B} and \textit{Gemma-3-27B}~\citep{gemma3}) and kept if at least two accept it.
The filtering is strict: only 9,891 of the mined questions are retained, which make up 36.8\% of the 26,894 training pairs, the remaining 17,003 coming from the taxonomy-driven generation.
The test set follows the same pipeline with questions from French-Instruct~\citep{frenchinstruct}, keeping only pairs accepted by all three judges, which yields 711 pairs (Section~\ref{sec:instruct_results}).
Table~\ref{tab:data-instruct} gives the statistics of the dataset, which is released with its pictogram and speech versions\footnote{\url{https://huggingface.co/datasets/audibeal74/instruct_v2_multi_modal}}.

\begin{table}[!h]
  \centering
  \small
  \begin{tabular}{lr}
    \hline
    \textbf{Split / source} & \textbf{\# Pairs} \\
    \hline
    \textit{Train} & \\
    \quad Taxonomy-driven generation & 17\,003 \\
    \quad Questions mined from the corpus & 9\,891 \\
    \quad \textbf{Total} & \textbf{26\,894} \\
    \hline
    \textit{Test} (French-Instruct) & 711 \\
    \hline
  \end{tabular}
  \caption{Number of question-answer pairs of the instruction dataset, per split and source. Each pair is available in text, pictograms and speech.}
  \label{tab:data-instruct}
\end{table}
\section{Results}
\label{sec:results}

\subsection{Text-to-Pictogram Generation: Manual Evaluation}
\label{sec:res-t2p}
We compare six systems in a blinded human ranking experiment on 40 sentences of the \textit{Medical} corpus~\cite{norre2025thesis,bouillon2017babeldr}, our main use case. One of the authors ranks the outputs of the six systems for each sentence, without knowing which system produced each output; several outputs can share the same rank. The six systems are:
\begin{enumerate}
    \item \textbf{Human}: pictogram sequences produced by trained annotators, none of whom are authors of this work;
    \item \textbf{\panta-v1}: the transcription model of FRAAC~\cite{FRAAC};
    \item \textbf{\panta-v3 SFT}: our model after Stage~2;
    \item \textbf{\panta-v3 GRPO-vis}: our model after Stage~3 with the visual reconstruction reward $r_{\text{BT}}^{\text{vis}}$;
    \item \textbf{\panta-v3 GRPO-gloss}: our model after Stage~3 with the gloss reconstruction reward $r_{\text{BT}}^{\text{gloss}}$;
    \item \textbf{\panta-v3 GRPO-min}: our model after Stage~3 with the min variant, which combines both rewards (Equation~\ref{eq:adv_min}).
\end{enumerate}
Table~\ref{tab:human_eval} reports the results.
As the ranking was done by a single annotator, who is also an author, these results should be taken as indicative; they are, however, consistent with our expectations.
The human references obtain the best mean rank (1.80) and are ranked first for 60\% of the items, as expected since they were produced by trained annotators for this corpus.
Our new SFT model obtains the same mean rank as our previous model (2.55) and a similar win rate (25.0\% against 22.5\%), although the two models were trained on different data: the corpus built from openly licensed sources with the modified RAPS pipeline is thus as good a training source as the non-public corpus of FRAAC.
Two fo the three GRPO variants improve the mean rank over the SFT model, the min (2.13) and gloss (2.17) variants more than the visual one (2.42).
Back-translation rewards are therefore a promising direction for pictogram generation.

\begin{table*}[!h]
  \centering
  \setlength{\tabcolsep}{4pt}
  \begin{tabular}{l *{6}{c} c}
    \hline
    & \multicolumn{2}{c}{\textbf{BLEU}$\uparrow$} & \multicolumn{2}{c}{\textbf{METEOR}$\uparrow$} & \multicolumn{2}{c}{\textbf{WER}$\downarrow$} & \\
    \cmidrule(lr){2-3} \cmidrule(lr){4-5} \cmidrule(lr){6-7}
    \textbf{System} & Lemma & ID & Lemma & ID & Lemma & ID & \textbf{Len.} (ref  6.73) \\
    \panta-v3 SFT        & 34.90          & 25.28          & \textbf{60.88} & \textbf{44.45} & 45.58          & 58.48          & 7.06 \\
    \panta-v3 GRPO-gloss & 33.09          & 24.04          & 56.38          & 40.60          & 46.06          & 58.25          & 6.41 \\
    \panta-v3 GRPO-vis   & \textbf{36.34} & \textbf{27.01} & 60.41          & 43.08          & 42.75          & 55.65          & 6.66 \\
    \panta-v3 GRPO-min   & 35.25          & 26.15          & 59.34          & 42.70          & \textbf{41.77} & \textbf{54.30} & 6.36 \\
    \hline
  \end{tabular}%
  \caption{Text-to-pictogram generation. Best score per column in bold.}
  \label{tab:t2p_auto}
\end{table*}
Finally, we evaluate the same models with automatic metrics on the cleaned dataset of 121 sentences with human pictogram references proposed in FRAAC~\cite{FRAAC}.
We report BLEU, METEOR and WER, computed both on lemma sequences and on pictogram identifiers, together with the average sequence length (Table~\ref{tab:t2p_auto}).

Sequence length largely explains the differences between models.
\panta-v3 SFT produces sequences about 5\% longer than the references (7.06 against 6.73 pictograms on average), and obtains the best METEOR scores, since METEOR gives more weight to recall than to precision.
All three GRPO variants shorten the sequences, as intended by the length reward: GRPO-vis stays close to the reference length (6.66), while GRPO-gloss (6.41) and GRPO-min (6.36) fall about 5\% below it.

These length differences are reflected in the other metrics.
GRPO-vis, whose length is closest to the references, obtains the best BLEU, as BLEU penalizes outputs shorter than the reference.
GRPO-min obtains the best WER on both lemmas and identifiers: removing redundant pictograms reduces insertions, which outweighs the few missing ones.
GRPO-gloss, in contrast, obtains the lowest scores on almost all metrics: its shorter sequences seem to drop or change pictograms that carry meaning.

GRPO-min is thus the only variant that performs well in both the human evaluation, where it has the best mean rank, and the automatic metrics, where it has the best WER and the second-best BLEU.
Its shorter sequences are also easier to read for AAC users, which motivated the length reward.
We therefore use it as our final released model.

\begin{table}[!h]
  \centering
  \small
  \setlength{\tabcolsep}{5pt}
  \begin{tabular}{lcc}
    \hline
    \textbf{System} & \textbf{Mean rank}$\downarrow$ & \textbf{Win rate}$\uparrow$ \\
    \hline
    Human (reference)          & 1.80          & 60.0\%          \\
    \hline
    \panta-v3 GRPO-min         & \textbf{2.13} & 25.0\%          \\
    \panta-v3 GRPO-gloss       & 2.17          & \textbf{27.5\%} \\
    \panta-v3 GRPO-vis         & 2.42          & 17.5\%          \\
    \panta-v3 SFT              & 2.55          & 25.0\%          \\
    \panta-v1                  & 2.55          & 22.5\%          \\
    \hline
  \end{tabular}
  \caption{Human evaluation on 40 items. Mean rank: average rank given by the annotators (lower is better); Win rate: share of items where the system is ranked first.}
  \label{tab:human_eval}
\end{table}
\subsection{Pictogram-to-Text Translation}
\label{sec:res-p2t}
Pictogram-to-text translation is essential for communication between AAC and non-AAC speakers, and indirectly measures how well a system interprets pictogram input.
We evaluate it on \textit{Medical}~\citep{norre2025thesis} and \textit{Email}~\citep{norre2021extending,sevens2017simplified} (240 and 103 test sentences), and compare \panta-v3 after Stage~2 with the six systems of FRAAC~\cite{FRAAC}, whose scores we report from that paper: five use the frozen Ministral-3-8B backbone with different pictogram representations (images, lemmas or identifiers), and \panta-v2 fine-tunes the backbone.
The prompt includes $k \in \{0, 2, 4, 8\}$ few-shot examples from the same corpus; scores are averaged over 5 seeds, and we report BERTScore~\cite{bertscore} with CamemBERT~\cite{camembert}, BLEU and WER.

\begin{table}[!h]
  \centering
  \small
  \setlength{\tabcolsep}{5pt}
  \renewcommand{\arraystretch}{1.05}
  \resizebox{\columnwidth}{!}{%
  \begin{tabular}{l *{6}{c}}
    \toprule
    & \multicolumn{3}{c}{\textbf{Email}} & \multicolumn{3}{c}{\textbf{Medical}} \\
    \cmidrule(lr){2-4} \cmidrule(l){5-7}
    $k$ & BS$\uparrow$ & BLEU$\uparrow$ & WER$\downarrow$ & BS$\uparrow$ & BLEU$\uparrow$ & WER$\downarrow$ \\
    \midrule
    \multicolumn{7}{l}{\textsc{Pictograms as images}} \\[1pt]
    \multicolumn{7}{l}{\quad\textit{Ministral-3-8B (separate images)}} \\
    \quad 0 & $-$0.4 & 1.3 & 151.0 & 6.3  & 1.1 & 165.8 \\
    \quad 2 & 3.1  & 2.5 & 126.0 & 15.1 & 2.5 & 122.3 \\
    \quad 4 & 5.5  & 2.7 & 119.5 & 17.8 & 4.6 & 106.4 \\
    \quad 8 & 8.2  & 4.0 & 110.1 & 20.8 & 5.7 & 99.4  \\
    \addlinespace[3pt]
    \multicolumn{7}{l}{\quad\textit{Ministral-3-8B (merged images)}} \\
    \quad 0 & 0.3  & 1.7 & 166.6 & 6.2  & 1.1 & 163.8 \\
    \quad 2 & 2.2  & 2.5 & 122.8 & 13.1 & 2.6 & 123.2 \\
    \quad 4 & 4.3  & 3.0 & 114.3 & 18.6 & 5.1 & 106.9 \\
    \quad 8 & 6.8  & 3.9 & 114.8 & 21.6 & 6.2 & 99.7  \\
    \midrule
    \multicolumn{7}{l}{\textsc{Pictograms as text}} \\[1pt]
    \multicolumn{7}{l}{\quad\textit{Ministral-3-8B (lemmas)}} \\
    \quad 0 & 36.6 & \textbf{17.3} & 91.6          & 36.8 & 11.1 & 101.5 \\
    \quad 2 & 43.5 & \textbf{22.5} & \textbf{74.3} & 41.4 & 12.4 & 95.6  \\
    \quad 4 & 43.4 & \textbf{22.0} & \textbf{73.9} & 44.2 & 15.2 & 85.0  \\
    \quad 8 & 45.1 & \textbf{24.9} & 69.5          & 49.5 & 22.1 & 72.8  \\
    \addlinespace[3pt]
    \multicolumn{7}{l}{\quad\textit{\panta-v1 (IDs)}} \\
    \quad 0 & 27.5 & 12.2 & 91.4 & 42.0 & 17.7 & 82.8 \\
    \quad 2 & 32.5 & 14.7 & 85.0 & 48.5 & 23.3 & 72.2 \\
    \quad 4 & 34.3 & 15.8 & 82.9 & 50.1 & 24.4 & 69.8 \\
    \quad 8 & 35.9 & 16.4 & 82.0 & 51.7 & 26.3 & 65.8 \\
    \midrule
    \multicolumn{7}{l}{\textsc{Ours, frozen backbone}} \\[1pt]
    \multicolumn{7}{l}{\quad\textit{\panta-v1}} \\
    \quad 0 & 37.3 & 15.3 & 88.1 & 51.5 & \textbf{24.0} & \textbf{71.6} \\
    \quad 2 & 39.8 & 17.3 & 78.0 & 54.7 & 26.4          & \textbf{65.3} \\
    \quad 4 & 42.5 & 19.3 & 74.9 & 54.7 & 28.5          & 62.4          \\
    \quad 8 & 45.9 & 21.4 & 71.2 & 56.0 & 31.1          & 59.5          \\
    \midrule
    \multicolumn{7}{l}{\textsc{Ours, trained backbone}} \\[1pt]
    \multicolumn{7}{l}{\quad\textit{\panta-v2}} \\
    \quad 0 & 48.0 & 14.2 & 95.5 & 51.7 & 12.2          & 101.3 \\
    \quad 2 & 50.4 & 16.8 & 83.5 & 63.2 & \textbf{27.1} & 65.7  \\
    \quad 4 & 50.6 & 18.4 & 79.9 & 63.9 & 29.7          & 62.6  \\
    \quad 8 & 54.1 & 19.0 & 82.1 & 66.8 & 32.9          & 58.2  \\
    \addlinespace[3pt]
    \multicolumn{7}{l}{\quad\textit{\panta-v3}} \\
    \quad 0 & \textbf{52.2} & 17.0 & \textbf{83.8} & \textbf{57.3} & 14.3          & 93.8          \\
    \quad 2 & \textbf{55.2} & 20.0 & 77.2          & \textbf{63.8} & 25.0          & 71.1          \\
    \quad 4 & \textbf{55.5} & 21.5 & 74.4          & \textbf{67.0} & \textbf{31.7} & \textbf{60.2} \\
    \quad 8 & \textbf{58.8} & 24.4 & \textbf{68.2} & \textbf{68.7} & \textbf{35.9} & \textbf{54.8} \\
    \bottomrule
  \end{tabular}%
  }
  \caption{Pictogram-to-text translation results ($k$: number of in-context examples). Best score per $k$ and column in bold.}
  \label{tab:p2t}
\end{table}

\panta-v3 obtains the best BERTScore on both corpora and for every $k$ (Table~\ref{tab:p2t}), and the lowest WER with 8 examples.
Fine-tuning the backbone explains its gain over the frozen-backbone systems, and, since \panta-v2 shares its architecture, the gain over \panta-v2 comes from our new training data (Section~\ref{sec:corpus}).
Without examples, the trained-backbone models produce sentences close in meaning to the references but worded differently (BERTScore high, BLEU 14.3 on \textit{Medical}); two examples are enough to align the wording (BLEU 25.0).
Only Ministral-3-8B with lemmas remains better in BLEU on \textit{Email}, as lemmas give the exact words behind each pictogram.

\subsection{Speech-to-Text Transcription}
\label{sec:res-s2t}
We evaluate the speech recognition ability of \panta-v3 on four French corpora: ESTER~\cite{ESTER}, ETAPE~\cite{etape}, REPERE~\cite{repere} and ESLO~\cite{eslo}, the latter consisting of spontaneous conversational speech.
We compare it with Whisper-large-v3~\cite{Whisper}, Canary-1B-v2~\cite{canary} and Voxtral-Mini-3B-2507~\cite{voxtralMini}.
We report WER and CER after case and punctuation normalization, as well as the hallucination rate, defined as the share of utterances with a WER above 100\%.

\begin{table}[!h]
  \centering
  \setlength{\tabcolsep}{4pt}
  \resizebox{\columnwidth}{!}{%
  \begin{tabular}{lccccc}
    \hline
    \textbf{System} & ESTER & ETAPE & ESLO & REPERE & Macro \\
    \hline
    \multicolumn{6}{l}{\textit{WER}$\downarrow$} \\
    Whisper-large-v3 & \textbf{8.11} & \textbf{21.97} & 37.17          & \textbf{9.44} & \textbf{19.17} \\
    Canary-1B-v2     & 8.95          & 24.46          & 39.55          & 10.32         & 20.82          \\
    Voxtral-Mini-3B  & 8.53          & 22.53          & 38.59          & 9.45          & 19.78          \\
    \panta-v3        & 8.61          & \textbf{21.97} & \textbf{36.95} & 9.91          & 19.36          \\
    \hline
    \multicolumn{6}{l}{\textit{CER}$\downarrow$} \\
    Whisper-large-v3 & \textbf{4.46} & 15.35          & 27.54          & 5.69          & 13.26          \\
    Canary-1B-v2     & 4.69          & 16.53          & 28.52          & 5.99          & 13.93          \\
    Voxtral-Mini-3B  & 4.54          & 15.75          & 28.17          & \textbf{5.60} & 13.52          \\
    \panta-v3        & 4.54          & \textbf{15.08} & \textbf{27.11} & 5.70          & \textbf{13.11} \\
    \hline
    \multicolumn{6}{l}{\textit{Hallucinations}$\downarrow$} \\
    Whisper-large-v3 & 0.47          & 10.52          & 11.07          & 0.68          & 5.69          \\
    Canary-1B-v2     & 0.74          & 12.44          & 13.27          & 0.96          & 6.85          \\
    Voxtral-Mini-3B  & 0.37          & 10.70          & 11.95          & 0.71          & 5.93          \\
    \panta-v3        & \textbf{0.27} & \textbf{8.75}  & \textbf{10.11} & \textbf{0.52} & \textbf{4.91} \\
    \hline
  \end{tabular}%
  }
  \caption{Speech recognition results (\%) on four French corpora. Best score per column and metric in bold.}
  \label{tab:asr}
\end{table}

Table~\ref{tab:asr} shows that \panta-v3 performs on par with Whisper-large-v3, with a macro WER of 19.36 against 19.17.
It obtains the best WER and CER on ESLO, the most spontaneous corpus, and the best macro CER (13.11).
It also outperforms Voxtral-Mini-3B and Canary-1B-v2 on macro WER and CER.

\panta-v3 obtains the lowest hallucination rate on all four corpora, with a macro average of 4.91\%, against 5.69\% for Whisper-large-v3 and 5.93\% for Voxtral-Mini-3B.
This is a notable result, since LLM-based decoders are usually more prone to hallucinations than dedicated ASR models.
For AAC users, it means that the model rarely produces a transcription unrelated to what was said.
Adding pictogram and instruction-following abilities to the model thus does not degrade its speech recognition.

\subsection{Text-to-Speech Generation}
\label{sec:res-tts}
We evaluate the generated speech with three metrics:
\begin{itemize}
    \item \textbf{MOS}: the mean opinion score predicted by UTMOS-v2~\cite{utmosv2}, a neural model that approximates human ratings of speech quality without a reference (from 1 to 5, higher is better);
    \item \textbf{Speaker similarity}: the cosine similarity between the speaker embeddings of the generated speech and of the target voice, computed with ECAPA-TDNN~\cite{Ecapa} (\url{speechbrain/spkrec-ecapa-voxceleb});
    \item \textbf{WER}: the intelligibility of the generated speech, measured as the word error rate between its transcription by Whisper-large-v3~\cite{Whisper} and the target text, after normalization (lower is better).
\end{itemize}
We compare three systems on the test set of our instruction dataset: Voxtral TTS~\cite{voxtral}, \panta-v3 SFT and \panta-v3 GRPO.
In the text-to-speech setting, the model reads the input text; in the spoken-answer setting, it answers the question, asked in text, pictograms or speech, with speech.
\begin{table}[!h]
  \centering
  \small
  \setlength{\tabcolsep}{4pt}
  \begin{tabular}{llccc}
    \hline
    \textbf{System} & \textbf{Input} & \textbf{SIM}$\uparrow$ & \textbf{WER}$\downarrow$ & \textbf{MOS}$\uparrow$ \\
    \hline
    \multicolumn{5}{l}{\textit{Text-to-speech}} \\
    Voxtral-TTS            & Text   & 0.174          & \textbf{2.01} & 3.34          \\
    \panta-v3 SFT          & Text   & 0.596          & 2.70          & 3.36          \\
    \panta-v3 GRPO         & Text   & \textbf{0.615} & 2.91          & \textbf{3.58} \\
    \hline
    \multicolumn{5}{l}{\textit{Spoken answers}} \\
    \panta-v3 SFT          & Text   & 0.598          & \textbf{1.83} & 3.35          \\
    \panta-v3 GRPO         & Text   & \textbf{0.617} & 1.86          & \textbf{3.57} \\
    \hline
    \panta-v3 SFT          & Picto  & 0.598          & \textbf{1.61} & 3.35          \\
    \panta-v3 GRPO         & Picto  & \textbf{0.616} & 1.69          & \textbf{3.58} \\
    \hline
    \panta-v3 SFT          & Speech & 0.599          & \textbf{1.69} & 3.35          \\
    \panta-v3 GRPO         & Speech & \textbf{0.616} & \textbf{1.69} & \textbf{3.57} \\
    \hline
  \end{tabular}
  \caption{Speech generation evaluation. Best score per block in bold.}
  \label{tab:eval_speech_generated}
\end{table}

Table~\ref{tab:eval_speech_generated} reports the results.
In the text-to-speech setting, Voxtral TTS obtains the lowest WER (2.01 against 2.70 for \panta-v3 SFT), but a much lower speaker similarity (0.174 against 0.596), as \panta-v3 is fine-tuned on the target voice.
Before GRPO, both systems obtain a similar MOS (3.34 and 3.36).

GRPO improves the MOS by about 0.22 points (from 3.36 to 3.58) and the speaker similarity by about 0.02 in all four settings.
The WER, in contrast, slightly increases (+0.21 in text-to-speech, at most +0.08 for spoken answers), although the WER reward has the largest weight.
A possible explanation is that the WER was already low after Stage~2 (below 3\%), which left little room for improvement, whereas the MOS had more.

Spoken answers obtain a lower WER than text-to-speech (1.61 to 1.86 against 2.70 and 2.91), possibly because answers are short sentences with everyday vocabulary.
Overall, GRPO makes the generated speech more natural and closer to the target voice, while keeping it intelligible, with a WER below 3\% in all settings.

\subsection{Speech-to-Pictogram Generation}
\label{sec:res-s2p}

Speech-to-pictogram generation, enabled by the speech encoder of \panta-v3, displays a spoken utterance directly as pictograms, for instance when a caregiver addresses an AAC user.
We evaluate it on Propicto-eval~\cite{dataset_cecile} (3,005 recordings of 860 sentences) with three inputs: the written sentence (\textbf{Text}), the recording processed end to end (\textbf{Speech}), and a cascade in which \panta-v3 first transcribes the recording (\textbf{ASR $\rightarrow$ text}; WER of 7.4\%).
We report WER and BLEU on lemma sequences.

\begin{table}[!h]
  \centering
  \setlength{\tabcolsep}{4pt}
  \resizebox{\columnwidth}{!}{%
  \begin{tabular}{llcccc}
    \hline
    & & \multicolumn{2}{c}{\textbf{vs.\ reference}} & \multicolumn{2}{c}{\textbf{vs.\ text-input output}} \\
    \cmidrule(lr){3-4}\cmidrule(lr){5-6}
    \textbf{Model} & \textbf{Input} & WER$\downarrow$ & BLEU$\uparrow$ & WER$\downarrow$ & BLEU$\uparrow$ \\
    \hline
    \multirow{3}{*}{SFT}
      & Text                   & 79.5 & 6.3 & --   & --   \\
      & Speech                 & 83.9 & 6.3 & 27.8 & 59.8 \\
      & ASR $\rightarrow$ text & 83.1 & 5.7 & 19.8 & 71.4 \\
    \hline
    \multirow{3}{*}{GRPO}
      & Text                   & 78.3 & 4.8 & --   & --   \\
      & Speech                 & 81.8 & 4.7 & 24.0 & 64.6 \\
      & ASR $\rightarrow$ text & 81.9 & 4.7 & 17.6 & 74.4 \\
    \hline
  \end{tabular}%
  }
  \caption{Speech-to-pictogram generation on Propicto-eval~\cite{dataset_cecile} (3,005 recordings of 860 sentences), computed on lemma sequences. ASR $\rightarrow$ text: cascade in which \panta-v3 first transcribes the speech, then translates the transcription into pictograms. Left: agreement with the rule-based references of Propicto-eval; right: agreement with the pictograms generated by the same model from the written sentence.}
  \label{tab:s2p}
\end{table}

\paragraph{Agreement with the references.}
The references of Propicto-eval are produced by a rule-based grammar~\cite{dataset_cecile} whose conventions differ from those of RAPS: even with text input, \panta-v3 only reaches a BLEU of 6.3 (Table~\ref{tab:s2p}), against 34.9 on the human references of Section~\ref{sec:res-t2p}.
These scores thus mainly reflect annotation conventions, but they show that speech input costs little: the WER increases by 4.4 points for the SFT model and 3.5 after GRPO, with an almost unchanged BLEU.

\paragraph{Consistency across input modalities.}
The same sentence should yield the same pictograms whether spoken or written, so we also compare the outputs from speech with those from text (Table~\ref{tab:s2p}, right).
GRPO improves this consistency: the WER between both outputs drops from 27.8 to 24.0, and identical sequences rise from 22.3\% to 29.2\%.
The cascade, which differs from text input only by the transcription, already reaches a divergence of 17.6, about 70\% of that of end-to-end speech: the divergence thus seems to come mainly from the transcription.
The end-to-end model is nevertheless not an implicit transcription, as its outputs still differ from those of the cascade when the transcription is perfect (WER of 19.4).
\subsection{Instruction-Following Results}
\label{sec:instruct_results}

We evaluate instruction following with the protocol of FRAAC \citep{FRAAC}, on the 711 held-out question--answer pairs from the French-Instruct subset of our dataset (Section~\ref{sec:instruct_dataset}).
Each question is given as text, as a pictogram sequence or as speech, and the model answers in every output modality.
Text is the main modality of the model, so the scores below are computed on the text answers. 

We compare our new model \textit{\panta-v3} with our previous model \textit{\panta-v2} \citep{FRAAC} and with their common backbone, \textit{Ministral-3-8B} \citep{ministral3}, prompted in 0-shot and 8-shot settings.
As the backbone only accepts text, this comparison is restricted to the text-to-text setting.

We report BLEU \citep{papineni2002bleu}, ROUGE-L \citep{rouge} and BERTScore \citep{bertscore} against the reference answers, the latter computed with CamemBERT \citep{camembert} and baseline rescaling.
Following \citet{FRAAC}, we complement these metrics with an LLM-as-a-judge evaluation.
Three judges, \textit{Mistral-Small-3.2-24B}\footnote{\url{https://huggingface.co/mistralai/Mistral-Small-3.2-24B-Instruct-2506}}, \textit{gpt-oss-120b} \citep{gptoss120b} and \textit{DeepSeek-R1-Distill-Qwen-32B} \citep{deepseek}, rate each answer for relevance, correctness and simplicity on a 5-point scale mapped to $[0,1]$.
The overall score is the mean over the three criteria and the three judges.
Unlike in \citet{FRAAC}, the reference answers of the test set are cleaner; as a consequence, judge scores are not directly comparable with those reported in \citet{FRAAC}.

\begin{table}[!h]
  \centering
  \small
  \setlength{\tabcolsep}{4pt}
  \resizebox{\columnwidth}{!}{%
  \begin{tabular}{llccccc}
    \hline
    \textbf{System} & \textbf{Input} & \textbf{BS}$\uparrow$ & \textbf{Rel.}$\uparrow$ & \textbf{Corr.}$\uparrow$ & \textbf{Simp.}$\uparrow$ & \textbf{Overall}$\uparrow$ \\
    \hline
    Ministral 0-shot & Text   & 47.31          & 0.812          & 0.822          & 0.794          & 0.810          \\
    Ministral 8-shot & Text   & 49.94          & 0.823          & 0.838          & 0.807          & 0.823          \\
    \panta-v2        & Text   & \textbf{55.09} & 0.839          & \textbf{0.874} & \textbf{0.840} & \textbf{0.851} \\
    \panta-v3        & Text   & 53.94          & \textbf{0.847} & 0.864          & 0.814          & 0.842          \\
    \hline
    \panta-v2        & Picto  & 46.19          & 0.672          & 0.718          & \textbf{0.804} & 0.731          \\
    \panta-v3        & Picto  & \textbf{49.35} & \textbf{0.731} & \textbf{0.792} & 0.792          & \textbf{0.772} \\
    \hline
    \panta-v3        & Speech & 49.65          & 0.733          & 0.757          & 0.788          & 0.760          \\
    \hline
  \end{tabular}%
  }
  \caption{Instruction-following results on the French-Instruct test set, by input modality of the question; answers are evaluated in text.}
  \label{tab:judge}
\end{table}

Table~\ref{tab:judge} shows that, with text input, both \panta models outperform their backbone, whether prompted in 0-shot or 8-shot settings.
\panta-v2 obtains slightly better scores than \panta-v3 on most criteria, but the gap remains small (0.851 against 0.842 overall), and \panta-v3 obtains the best relevance score.

The main improvement of \panta-v3 appears with pictogram input.
Its overall score rises from 0.731 to 0.772, mainly driven by correctness (from 0.718 to 0.792), and its BERTScore improves by 3.2 points.
This is consistent with its better pictogram-to-text translation (Section~\ref{sec:res-p2t}): the model understands pictogram questions better, and therefore answers them more accurately.

With speech input, \panta-v3 reaches a BERTScore and a relevance score similar to those obtained with pictograms, but a lower correctness (0.757 against 0.792), and thus a slightly lower overall score (0.760 against 0.772).
This result is unexpected, since pictogram sequences lose information by construction, whereas speech carries at least as much information as text.
We see two possible explanations.
First, speech questions are encoded into much longer token sequences than text or pictogram questions, which may make the question harder to exploit for the backbone.
Second, the instruction data with speech input remain small compared to the data used to align speech with the backbone, so the model may not have learned to answer spoken questions as well as it transcribes them.
For both input modalities, a clear gap remains with text input (0.842), which leaves room for improvement in the next versions of the model.
\section{Conclusion}
\label{sec:conclusion}

We introduced FRAAC-v2, which addresses the main limitations of FRAAC~\cite{FRAAC}: closed data, no speech input, and no post-training of the output decoders.
We built a text-pictogram corpus of 1.9 million pairs from openly licensed sources, with a version of RAPS that merges its three LLM calls into one and roughly halves its inference time.
On these data, we trained \panta-v3, to our knowledge the first model that takes text, pictograms or speech as input, and translates between these modalities or answers questions in all three.

In a human ranking study, \panta-v3 trained on open data only is ranked on par with our previous model trained on non-public data, which shows that the open corpus can replace the non-public one.
GRPO with back-translation rewards further improves pictogram generation; the variant that takes the minimum of the visual and gloss rewards is the only one that performs well in both the human evaluation and the automatic metrics.
For speech generation, GRPO increases the predicted MOS and the speaker similarity while keeping the WER below 3\%.
Finally, \panta-v3 answers pictogram questions better than our previous model, but answers to pictogram and speech questions remain less accurate than answers to text questions.
Future work will focus on reducing this gap.
\section*{Limitations}
With the resources available, we could only rely on annotators from our
laboratory: none of our evaluations involve AAC users, so our results reflect
the judgments of these annotators, not the needs of people who rely on
pictogram-based communication. Involving AAC users and speech therapists will
be essential in future work.

\bibliography{custom}

@misc{qwentwo,
      title={Qwen2.5-Omni Technical Report}, 
      author={Jin Xu and Zhifang Guo and Jinzheng He and Hangrui Hu and Ting He and Shuai Bai and Keqin Chen and Jialin Wang and Yang Fan and Kai Dang and Bin Zhang and Xiong Wang and Yunfei Chu and Junyang Lin},
      year={2025},
      eprint={2503.20215},
      archivePrefix={arXiv},
      primaryClass={cs.CL},
      url={https://arxiv.org/abs/2503.20215}, 
}

@misc{qwen3,
      title={Qwen3 Technical Report}, 
      author={An Yang and Anfeng Li and Baosong Yang and Beichen Zhang and Binyuan Hui and Bo Zheng and Bowen Yu and Chang Gao and Chengen Huang and Chenxu Lv and Chujie Zheng and Dayiheng Liu and Fan Zhou and Fei Huang and Feng Hu and Hao Ge and Haoran Wei and Huan Lin and Jialong Tang and Jian Yang and Jianhong Tu and Jianwei Zhang and Jianxin Yang and Jiaxi Yang and Jing Zhou and Jingren Zhou and Junyang Lin and Kai Dang and Keqin Bao and Kexin Yang and Le Yu and Lianghao Deng and Mei Li and Mingfeng Xue and Mingze Li and Pei Zhang and Peng Wang and Qin Zhu and Rui Men and Ruize Gao and Shixuan Liu and Shuang Luo and Tianhao Li and Tianyi Tang and Wenbiao Yin and Xingzhang Ren and Xinyu Wang and Xinyu Zhang and Xuancheng Ren and Yang Fan and Yang Su and Yichang Zhang and Yinger Zhang and Yu Wan and Yuqiong Liu and Zekun Wang and Zeyu Cui and Zhenru Zhang and Zhipeng Zhou and Zihan Qiu},
      year={2025},
      eprint={2505.09388},
      archivePrefix={arXiv},
      primaryClass={cs.CL},
      url={https://arxiv.org/abs/2505.09388}, 
}

@article{mini-omni,
  title={Mini-omni: Language models can hear, talk while thinking in streaming},
  author={Xie, Zhifei and Wu, Changqiao},
  journal={arXiv preprint arXiv:2408.16725},
  year={2024}
}

@article{mini-omni2,
  title={Mini-omni2: Towards open-source gpt-4o with vision, speech and duplex capabilities},
  author={Xie, Zhifei and Wu, Changqiao},
  journal={arXiv preprint arXiv:2410.11190},
  year={2024}
}

@article{moshi,
  title={Moshi: a speech-text foundation model for real-time dialogue},
  author={D{\'e}fossez, Alexandre and Mazar{\'e}, Laurent and Orsini, Manu and Royer, Am{\'e}lie and P{\'e}rez, Patrick and J{\'e}gou, Herv{\'e} and Grave, Edouard and Zeghidour, Neil},
  journal={arXiv preprint arXiv:2410.00037},
  year={2024}
}

@inproceedings{Whisper,
  title={Robust speech recognition via large-scale weak supervision},
  author={Radford, Alec and Kim, Jong Wook and Xu, Tao and Brockman, Greg and McLeavey, Christine and Sutskever, Ilya},
  booktitle={International conference on machine learning},
  pages={28492--28518},
  year={2023},
  organization={PMLR}
}

@article{LLava,
  title={Visual instruction tuning},
  author={Liu, Haotian and Li, Chunyuan and Wu, Qingyang and Lee, Yong Jae},
  journal={Advances in neural information processing systems},
  volume={36},
  pages={34892--34916},
  year={2023}
}

@inproceedings{dataset_cecile,
  title={A multimodal French corpus of aligned speech, text, and pictogram sequences for speech-to-pictogram machine translation},
  author={Macaire, Cecile and Dion, Chloe and Arrigo, Jordan and Lemaire, Claire and Esperan{\c{c}}a-Rodier, Emmanuelle and Lecouteux, Benjamin and Schwab, Didier},
  booktitle={LREC-COLING 2024},
  year={2024}
}

@inproceedings{METEOR,
    title = "{METEOR}: An Automatic Metric for {MT} Evaluation with Improved Correlation with Human Judgments",
    author = "Banerjee, Satanjeev  and
      Lavie, Alon",
    editor = "Goldstein, Jade  and
      Lavie, Alon  and
      Lin, Chin-Yew  and
      Voss, Clare",
    booktitle = "Proceedings of the {ACL} Workshop on Intrinsic and Extrinsic Evaluation Measures for Machine Translation and/or Summarization",
    month = jun,
    year = "2005",
    address = "Ann Arbor, Michigan",
    publisher = "Association for Computational Linguistics",
    url = "https://aclanthology.org/W05-0909/",
    pages = "65--72"
}

@misc{sparktts,
      title={Spark-TTS: An Efficient LLM-Based Text-to-Speech Model with Single-Stream Decoupled Speech Tokens}, 
      author={Xinsheng Wang and Mingqi Jiang and Ziyang Ma and Ziyu Zhang and Songxiang Liu and Linqin Li and Zheng Liang and Qixi Zheng and Rui Wang and Xiaoqin Feng and Weizhen Bian and Zhen Ye and Sitong Cheng and Ruibin Yuan and Zhixian Zhao and Xinfa Zhu and Jiahao Pan and Liumeng Xue and Pengcheng Zhu and Yunlin Chen and Zhifei Li and Xie Chen and Lei Xie and Yike Guo and Wei Xue},
      year={2025},
      eprint={2503.01710},
      archivePrefix={arXiv},
      primaryClass={cs.SD},
      url={https://arxiv.org/abs/2503.01710}, 
}

@article{whisperx,
  title={WhisperX: Time-Accurate Speech Transcription of Long-Form Audio},
  author={Bain, Max and Huh, Jaesung and Han, Tengda and Zisserman, Andrew},
  journal={INTERSPEECH 2023},
  pages={4489--4493},
  year={2023}
}

@misc{Silero,
  author = {Silero Team},
  title = {Silero Models: pre-trained text-to-speech models made embarrassingly simple},
  year = {2025},
  publisher = {GitHub},
  journal = {GitHub repository},
  howpublished = {\url{https://github.com/snakers4/silero-models}},
  commit = {insert_some_commit_here},
  email = {hello@silero.ai}
}

@inproceedings{Pyannote,
  title={pyannote. audio 2.1 speaker diarization pipeline: principle, benchmark, and recipe},
  author={Bredin, Herv{\'e}},
  booktitle={24th Interspeech Conference (INTERSPEECH 2023)},
  pages={1983--1987},
  year={2023}
}

@article{canary,
  title={Canary-1b-v2 and parakeet-tdt-0.6 b-v3: Efficient and high-performance models for multilingual asr and ast},
  author={Sekoyan, Monica and Koluguri, Nithin Rao and Tadevosyan, Nune and Zelasko, Piotr and Bartley, Travis and Karpov, Nikolay and Balam, Jagadeesh and Ginsburg, Boris},
  journal={arXiv preprint arXiv:2509.14128},
  year={2025}
}

@inproceedings{pantagruel,
  TITLE = {{Pantagruel: Unified Self-Supervised Encoders for French Text and Speech}},
  AUTHOR = {Le, Phuong-Hang and Pelloin, Valentin and Chatelain, Arnault and Bouziane, Maryem and Ghennai, Mohammed and Guan, Qianwen and Milintsevich, Kirill and Mdhaffar, Salima and Mannion, Aidan and Defauw, Nils and Gu, Shuyue and Audibert, Alexandre and Dinarelli, Marco and Est{\`e}ve, Yannick and Goeuriot, Lorraine and Lalande, Steffen and Herv{\'e}, Nicolas and Coavoux, Maximin and Portet, Fran{\c c}ois and Ollion, {\'E}tienne and Candito, Marie and Peyrard, Maxime and Rossato, Solange and Lecouteux, Benjamin and Nardy, Aur{\'e}lie and S{\'e}rasset, Gilles and Segonne, Vincent and Evain, Sol{\`e}ne and Fabre, Diandra and Schwab, Didier},
  BOOKTITLE = {{Proceedings of the Fifteenth Language Resources and Evaluation Conference (LREC 2026)}},
  ADDRESS = {Palma, Spain},
  PAGES = {10168-10191},
  YEAR = {2026}
}

@inproceedings{MLS,
   title={MLS: A Large-Scale Multilingual Dataset for Speech Research},
   url={http://dx.doi.org/10.21437/Interspeech.2020-2826},
   DOI={10.21437/interspeech.2020-2826},
   booktitle={Interspeech 2020},
   publisher={ISCA},
   author={Pratap, Vineel and Xu, Qiantong and Sriram, Anuroop and Synnaeve, Gabriel and Collobert, Ronan},
   year={2020},
   month=Oct, pages={2757–2761},
   collection={interspeech_2020} }

@inproceedings{epac,
  title={The EPAC corpus: Manual and automatic annotations of conversational speech in french broadcast news.},
  author={Esteve, Yannick and Bazillon, Thierry and Antoine, Jean-Yves and B{\'e}chet, Fr{\'e}d{\'e}ric and Farinas, J{\'e}r{\^o}me},
  booktitle={LREC},
  year={2010}
}

@inproceedings{yodas,
    title={Yodas: Youtube-oriented dataset for audio and speech},
  author={Li, Xinjian and Takamichi, Shinnosuke and Saeki, Takaaki and Chen, William and Shiota, Sayaka and Watanabe, Shinji},
  booktitle={2023 IEEE Automatic Speech Recognition and Understanding Workshop (ASRU)},
  pages={1--8},
  year={2023}
}

@inproceedings{audiocite,
    title={Audiocite.net: A Large Spoken Read Dataset in French},
    author={Soline Felice and Solène Evain and Solange Rossato and François Portet},
    booktitle={The 2024 Joint International Conference on Computational Linguistics, Language Resources and Evaluation (LREC-COLING 2024)},
    year={2024}
}

@inproceedings{stanza,
 author = {Qi, Peng and Zhang, Yuhao and Zhang, Yuhui and Bolton, Jason and Manning, Christopher D.},
 booktitle = {Proceedings of the 58th Annual Meeting of the Association for Computational Linguistics: System Demonstrations},
 title = {Stanza: A {Python} Natural Language Processing Toolkit for Many Human Languages},
 url = {https://nlp.stanford.edu/pubs/qi2020stanza.pdf},
 year = {2020}
}

@article{vandeghinste2017translating,
  title={Translating text into pictographs},
  author={Vandeghinste, Vincent and Sevens, Ineke Schuurman Leen and Van Eynde, Frank},
  journal={Natural Language Engineering},
  volume={23},
  number={2},
  pages={217--244},
  year={2017},
  publisher={Cambridge University Press}
}

@book{sevens2018words,
  title={Words divide, pictographs unite: Pictograph communication technologies for people with an intellectual disability},
  author={Sevens, Leen and Van Eynde, F and Vandeghinste, V},
  publisher={lot publications},
  year={2018}
}

@inproceedings{sevens2015extending,
  title={Extending a Dutch text-to-pictograph converter to English and Spanish},
  author={Sevens, Leen and Vandeghinste, Vincent and Schuurman, Ineke and Van Eynde, Frank},
  booktitle={Proceedings of SLPAT 2015: 6th Workshop on Speech and Language Processing for Assistive Technologies},
  pages={110--117},
  year={2015}
}

@inproceedings{norre2021extending,
  title={Extending a text-to-pictograph system to French and to Arasaac},
  author={Norr{\'e}, Magali and Vandeghinste, Vincent and Bouillon, Pierrette and Fran{\c{c}}ois, Thomas},
  booktitle={Proceedings of the International Conference on Recent Advances in Natural Language Processing (RANLP 2021)},
  pages={1050--1059},
  year={2021}
}

@inproceedings{macaire2025overview,
  title={Overview of the 2025 ImageCLEFtoPicto Task-Investigating the Generation of Pictogram Sequences from Text and Speech.},
  author={Macaire, C{\'e}cile and Fabre, Diandra and Lecouteux, Benjamin and Schwab, Didier},
  booktitle={CLEF (Working Notes)},
  pages={2241--2248},
  year={2025}
}

@article{T5,
  title={Exploring the limits of transfer learning with a unified text-to-text transformer},
  author={Raffel, Colin and Shazeer, Noam and Roberts, Adam and Lee, Katherine and Narang, Sharan and Matena, Michael and Zhou, Yanqi and Li, Wei and Liu, Peter J},
  journal={Journal of machine learning research},
  volume={21},
  number={140},
  pages={1--67},
  year={2020}
}

@article{ministral3,
  title={Ministral 3},
  author={Liu, Alexander H and Khandelwal, Kartik and Subramanian, Sandeep and Jouault, Victor and Rastogi, Abhinav and Sad{\'e}, Adrien and Jeffares, Alan and Jiang, Albert and Cahill, Alexandre and Gavaudan, Alexandre and others},
  journal={arXiv preprint arXiv:2601.08584},
  year={2026}
}

@article{vikidia,
  title={Vikidia as a universal multilingual online encyclopedia for children},
  author={Hai-Nyzhnyk, Pavlo},
  journal={The Encyclopedia Herald of Ukraine},
  volume={14},
  pages={81--87},
  year={2022},
  publisher={National Academy of Sciences of Ukraine, Institute of Encyclopedic Research}
}

@misc{cosmopedia,
  author = {Ben Allal, Loubna and Lozhkov, Anton and Penedo, Guilherme and Wolf, Thomas and von Werra, Leandro},
  title = {Cosmopedia},
  month = feb,
  year = 2024,
  url = {https://huggingface.co/datasets/HuggingFaceTB/cosmopedia}
}

@article{gutenberg,
  title={A standardized project gutenberg corpus for statistical analysis of natural language and quantitative linguistics},
  author={Gerlach, Martin and Font-Clos, Francesc},
  journal={Entropy},
  volume={22},
  number={1},
  pages={126},
  year={2020},
  publisher={MDPI}
}

@article{nllb,
  title={No language left behind: Scaling human-centered machine translation},
  author={Costa-Juss{\`a}, Marta R and Cross, James and {\c{C}}elebi, Onur and Elbayad, Maha and Heafield, Kenneth and Heffernan, Kevin and Kalbassi, Elahe and Lam, Janice and Licht, Daniel and Maillard, Jean and others},
  journal={arXiv preprint arXiv:2207.04672},
  year={2022}
}

@misc{gptoss120b,
      title={gpt-oss-120b and gpt-oss-20b Model Card}, 
      author={OpenAI},
      year={2025},
      eprint={2508.10925},
      archivePrefix={arXiv},
      primaryClass={cs.CL},
      url={https://arxiv.org/abs/2508.10925}, 
}

@inproceedings{bertscore,
   title={{BERTScore}: Evaluating Text Generation with {BERT}},
  author={Tianyi Zhang and Varsha Kishore and Felix Wu and Kilian Q. Weinberger and Yoav Artzi},
  booktitle={International Conference on Learning Representations},
  year={2020}
}

@inproceedings{camembert,
   title={CamemBERT: a Tasty French Language Model},
   url={http://dx.doi.org/10.18653/v1/2020.acl-main.645},
   DOI={10.18653/v1/2020.acl-main.645},
   booktitle={Proceedings of the 58th Annual Meeting of the Association for Computational Linguistics},
   publisher={Association for Computational Linguistics},
   author={Martin, Louis and Muller, Benjamin and Ortiz Suárez, Pedro Javier and Dupont, Yoann and Romary, Laurent and de la Clergerie, Éric and Seddah, Djamé and Sagot, Benoît},
   year={2020},
   pages={7203–7219} }

@inproceedings{Ecapa,
  author    = {Brecht Desplanques and Jenthe Thienpondt and Kris Demuynck},
  title     = {{ECAPA-TDNN: Emphasized Channel Attention, Propagation and Aggregation in TDNN Based Speaker Verification}},
  year      = {2020},
  booktitle = {Interspeech 2020},
  pages     = {3830--3834}
}

@inproceedings{utmosv2,
  title     = {The T05 System for The {V}oice{MOS} {C}hallenge 2024: Transfer Learning from Deep Image Classifier to Naturalness {MOS} Prediction of High-Quality Synthetic Speech},
  author    = {Baba, Kaito and Nakata, Wataru and Saito, Yuki and Saruwatari, Hiroshi},
  booktitle = {IEEE Spoken Language Technology Workshop (SLT)},
  year      = {2024},
  pages     = {818--824},
  doi       = {10.1109/SLT61566.2024.10832315},
}

@inproceedings{ESTER,
    title = "Corpus description of the {ESTER} Evaluation Campaign for the Rich Transcription of {F}rench Broadcast News",
    author = "Galliano, S.  and
      Geoffrois, E.  and
      Gravier, G.  and
      Bonastre, J.-F.  and
      Mostefa, D.  and
      Choukri, K.",
    editor = "Calzolari, Nicoletta  and
      Choukri, Khalid  and
      Gangemi, Aldo  and
      Maegaard, Bente  and
      Mariani, Joseph  and
      Odijk, Jan  and
      Tapias, Daniel",
    booktitle = "Proceedings of the Fifth International Conference on Language Resources and Evaluation ({LREC}{'}06)",
    month = may,
    year = "2006",
    address = "Genoa, Italy",
    publisher = "European Language Resources Association (ELRA)",
    url = "https://aclanthology.org/L06-1400/"
}

@inproceedings{etape,
  title={The ETAPE corpus for the evaluation of speech-based TV content processing in the French language},
  author={Gravier, Guillaume and Adda, Gilles and Paulson, Niklas and Carr{\'e}, Matthieu and Giraudel, Aude and Galibert, Olivier},
  booktitle={8th International Conference on Language Resources and Evaluation (LREC 2012)},
  pages={na},
  year={2012}
}

@inproceedings{repere,
  title={The REPERE Corpus: a multimodal corpus for person recognition.},
  author={Giraudel, Aude and Carr{\'e}, Matthieu and Mapelli, Val{\'e}rie and Kahn, Juliette and Galibert, Olivier and Quintard, Ludovic},
  booktitle={LREC},
  pages={1102--1107},
  year={2012}
}

@inproceedings{pelloin2026data,
   title = "Data Selection Effects on Self-Supervised Learning of Audio Representations for {F}rench Audiovisual Broadcasts",
    author = "Pelloin, Valentin  and
      Bekkali, Lina  and
      Dehak, Reda  and
      Doukhan, David",
    booktitle = "Proceedings of the Fifteenth Language Resources and Evaluation Conference",
    year = "2026",
    address = "Palma de Mallorca, Spain",
    pages = "10221--10232"
}

@inproceedings{pictoeduca,
    title = "{P}icto{E}duca: Building a Dataset for {S}panish Text-to-Pictogram Generation",
    author = "Umeres, Alfonso Manuel Paredes  and
      Cabezudo, Marco Antonio Sobrevilla",
    editor = "Liakata, Maria  and
      Moreira, Viviane P.  and
      Zhang, Jiajun  and
      Jurgens, David",
    booktitle = "Findings of the {A}ssociation for {C}omputational {L}inguistics: {ACL} 2026",
    month = jul,
    year = "2026",
    address = "San Diego, California, United States",
    publisher = "Association for Computational Linguistics",
    url = "https://aclanthology.org/2026.findings-acl.1738/",
    doi = "10.18653/v1/2026.findings-acl.1738",
    pages = "34816--34828",
    ISBN = "979-8-89176-395-1"
}

@article{qwen-omni-3,
  title={Qwen3-omni technical report},
  author={Xu, Jin and Guo, Zhifang and Hu, Hangrui and Chu, Yunfei and Wang, Xiong and He, Jinzheng and Wang, Yuxuan and Shi, Xian and He, Ting and Zhu, Xinfa and others},
  journal={arXiv preprint arXiv:2509.17765},
  year={2025}
}

@article{pictobert,
  title={Pictobert: Transformers for next pictogram prediction},
  author={Pereira, Jayr Alencar and Mac{\^e}do, David and Zanchettin, Cleber and de Oliveira, Adriano Lorena In{\'a}cio and do Nascimento Fidalgo, Robson},
  journal={Expert Systems with Applications},
  volume={202},
  pages={117231},
  year={2022},
  publisher={Elsevier}
}

@article{perreira,
  title={Predictive authoring for brazilian portuguese augmentative and alternative communication},
  author={Pereira, Jayr and Nogueira, Rodrigo and Zanchettin, Cleber and Fidalgo, Robson},
  journal={Natural Language Processing},
  volume={31},
  number={2},
  pages={535--558},
  year={2025},
  publisher={Cambridge University Press}
}

@article{voxtral,
  title={Voxtral tts},
  author={Liu, Alexander H and Tacnet, Alexis and Ehrenberg, Andy and Lo, Andy and Sun, Chen-Yo and Lample, Guillaume and Lagarde, Henry and Delignon, Jean-Malo and Kim, Jaeyoung and Harvill, John and others},
  journal={arXiv preprint arXiv:2603.25551},
  year={2026}
}

@book{Beukelman_book_2020,
  author = {Beukelman, David R. and Light, Janice C.},
  publisher = {Brookes Publishing Co.},
  year = {2020},
  address   = {Baltimore, MD},
  edition   = {5},
  title = {Augmentative and Alternative Communication: Supporting Children and Adults with Complex Communication Needs}
}

@inproceedings{sevens2017simplified,
  title={Simplified text-to-pictograph translation for people with intellectual disabilities},
  author={Sevens, Leen and Vandeghinste, Vincent and Schuurman, Ineke and Van Eynde, Frank},
  booktitle={International Conference on Applications of Natural Language to Information Systems},
  pages={185--196},
  year={2017},
  organization={Springer}
}

@inproceedings{bouillon2017babeldr,
  title={Babeldr vs Google Translate: A user study at Geneva university hospitals (HUG)},
  author={Bouillon, Pierrette and Gerlach, Johanna and Spechbach, Herv{\'e} and Tsourakis, Nikolaos and Halimi, Sonia},
  booktitle={20th Annual Conference of the European Association for Machine Translation (EAMT)},
  pages={747--752},
  year={2017},
  organization={Czech Republic Prague}
}

@inproceedings{papineni2002bleu,
  title={Bleu: a method for automatic evaluation of machine translation},
  author={Papineni, Kishore and Roukos, Salim and Ward, Todd and Zhu, Wei-Jing},
  booktitle={Proceedings of the 40th annual meeting of the Association for Computational Linguistics},
  pages={311--318},
  year={2002}
}

@phdthesis{norre2025thesis,
  author = {Norr{\'e}, Magali},
  title  = {Traduction automatique du fran{\c{c}}ais vers les pictogrammes pour am{\'e}liorer la communication entre m{\'e}decins et patients avec une d{\'e}ficience intellectuelle en milieu hospitalier},
  school = {Universit{\'e} catholique de Louvain and Universit{\'e} de Gen{\`e}ve},
  year   = {2025},
  url    = {https://hdl.handle.net/2078.5/241403}
}

@article{deepseek,
  title={Deepseek-r1: Incentivizing reasoning capability in llms via reinforcement learning},
  author={Guo, Daya and Yang, Dejian and Zhang, Haowei and Song, Junxiao and Wang, Peiyi and Zhu, Qihao and Xu, Runxin and Zhang, Ruoyu and Ma, Shirong and Bi, Xiao and others},
  journal={arXiv preprint arXiv:2501.12948},
  year={2025}
}

@inproceedings{rouge,
    title = "{ROUGE}: A Package for Automatic Evaluation of Summaries",
    author = "Lin, Chin-Yew",
    booktitle = "Text Summarization Branches Out",
    month = jul,
    year = "2004",
    address = "Barcelona, Spain",
    publisher = "Association for Computational Linguistics",
    url = "https://aclanthology.org/W04-1013/",
    pages = "74--81"
}

@article{flamingo,
  title={Flamingo: a visual language model for few-shot learning},
  author={Alayrac, Jean-Baptiste and Donahue, Jeff and Luc, Pauline and Miech, Antoine and Barr, Iain and Hasson, Yana and Lenc, Karel and Mensch, Arthur and Millican, Katherine and Reynolds, Malcolm and others},
  journal={Advances in neural information processing systems},
  volume={35},
  pages={23716--23736},
  year={2022}
}

@ARTICLE{Hjuler2025-pr,
  title    = "Parlez-vous picto? A transformer-based approach for text-to-picto
              and speech-to-picto translation in french",
  author   = "Hjuler, Maja J and Fabre, Indira",
  journal  = "CLEF",
  pages    = "2461--2475",
  year     =  2025
}

@inproceedings{model-dedup,
    title = "Sentence-BERT: Sentence Embeddings using Siamese BERT-Networks",
    author = "Reimers, Nils and Gurevych, Iryna",
    booktitle = "Proceedings of the 2019 Conference on Empirical Methods in Natural Language Processing",
    month = nov,
    year = "2019",
    publisher = "Association for Computational Linguistics",
    url = "http://arxiv.org/abs/1908.10084",
}

@article{audiobox-aesthetics,
    title={Meta Audiobox Aesthetics: Unified Automatic Quality Assessment for Speech, Music, and Sound},
    author={Andros Tjandra and Yi-Chiao Wu and Baishan Guo and John Hoffman and Brian Ellis and Apoorv Vyas and Bowen Shi and Sanyuan Chen and Matt Le and Nick Zacharov and Carleigh Wood and Ann Lee and Wei-Ning Hsu},
    journal={arXiv preprint arXiv:2502.05139},
    year={2025},
    url={https://arxiv.org/abs/2502.05139}
}

@article{grpo,
  title={Deepseekmath: Pushing the limits of mathematical reasoning in open language models},
  author={Shao, Zhihong and Wang, Peiyi and Zhu, Qihao and Xu, Runxin and Song, Junxiao and Bi, Xiao and Zhang, Haowei and Zhang, Mingchuan and Li, YK and Wu, Yang and others},
  journal={arXiv preprint arXiv:2402.03300},
  year={2024}
}

@article{FRAAC,
  title={{FRAAC}: A French Multimodal Large Language Model and Dataset for Pictogram-Based Augmentative and Alternative Communication},
  author={Audibert, Alexandre and Hjuler, Maja Jonck and Favre, Benoit and Portet, Fran{\c{c}}ois},
  journal={arXiv preprint arXiv:2611.20094},
  year={2026}
}

@misc{voxtralMini,
      title={Voxtral}, 
      author={Alexander H. Liu and Andy Ehrenberg and Andy Lo and Clément Denoix and Corentin Barreau and Guillaume Lample and Jean-Malo Delignon and Khyathi Raghavi Chandu and Patrick von Platen and Pavankumar Reddy Muddireddy and Sanchit Gandhi and Soham Ghosh and Srijan Mishra and Thomas Foubert and Abhinav Rastogi and Adam Yang and Albert Q. Jiang and Alexandre Sablayrolles and Amélie Héliou and Amélie Martin and Anmol Agarwal and Antoine Roux and Arthur Darcet and Arthur Mensch and Baptiste Bout and Baptiste Rozière and Baudouin De Monicault and Chris Bamford and Christian Wallenwein and Christophe Renaudin and Clémence Lanfranchi and Darius Dabert and Devendra Singh Chaplot and Devon Mizelle and Diego de las Casas and Elliot Chane-Sane and Emilien Fugier and Emma Bou Hanna and Gabrielle Berrada and Gauthier Delerce and Gauthier Guinet and Georgii Novikov and Guillaume Martin and Himanshu Jaju and Jan Ludziejewski and Jason Rute and Jean-Hadrien Chabran and Jessica Chudnovsky and Joachim Studnia and Joep Barmentlo and Jonas Amar and Josselin Somerville Roberts and Julien Denize and Karan Saxena and Karmesh Yadav and Kartik Khandelwal and Kush Jain and Lélio Renard Lavaud and Léonard Blier and Lingxiao Zhao and Louis Martin and Lucile Saulnier and Luyu Gao and Marie Pellat and Mathilde Guillaumin and Mathis Felardos and Matthieu Dinot and Maxime Darrin and Maximilian Augustin and Mickaël Seznec and Neha Gupta and Nikhil Raghuraman and Olivier Duchenne and Patricia Wang and Patryk Saffer and Paul Jacob and Paul Wambergue and Paula Kurylowicz and Philomène Chagniot and Pierre Stock and Pravesh Agrawal and Rémi Delacourt and Romain Sauvestre and Roman Soletskyi and Sagar Vaze and Sandeep Subramanian and Saurabh Garg and Shashwat Dalal and Siddharth Gandhi and Sumukh Aithal and Szymon Antoniak and Teven Le Scao and Thibault Schueller and Thibaut Lavril and Thomas Robert and Thomas Wang and Timothée Lacroix and Tom Bewley and Valeriia Nemychnikova and Victor Paltz and Virgile Richard and Wen-Ding Li and William Marshall and Xuanyu Zhang and Yihan Wan and Yunhao Tang},
      year={2025},
      eprint={2507.13264},
      archivePrefix={arXiv},
      primaryClass={cs.SD},
      url={https://arxiv.org/abs/2507.13264}, 
}

@article{eslo,
  title={Un grand corpus oral disponible: le Corpus d’Orl{\'e}ans 1968-2012 [A Large available oral corpus: Orleans corpus 1968-2012]},
  author={Eshkol, Iris and Baude, Olivier and Maurel, Denis and Hriba, Linda and Dugua, C{\'e}line and Tellier, Isabelle},
  journal={Traitement automatique des langues},
  volume={52},
  number={3},
  pages={17--46},
  year={2011}
}

@article{gemma3,
  title={Gemma 3 Technical Report},
  author={{Gemma Team}},
  journal={arXiv preprint arXiv:2503.19786},
  year={2025}
}

@misc{frenchinstruct,
  title={French Instruct},
  author={{angeluriot}},
  howpublished={\url{https://huggingface.co/datasets/angeluriot/french_instruct}},
  year={2024}
}

@article{liu2025grpotts,
  title={Group Relative Policy Optimization for Text-to-Speech with Large Language Models},
  author={Liu, Chang and Hu, Ya-Jun and Gao, Ying-Ying and Zhang, Shi-Lei and Ling, Zhen-Hua},
  journal={arXiv preprint arXiv:2509.18798},
  year={2025}
}

@article{sun2025f5r,
  title={{F5R-TTS}: Improving Flow-Matching based Text-to-Speech with Group Relative Policy Optimization},
  author={Sun, Xiaohui and Xiao, Ruitong and Mo, Jianye and Wu, Bowen and Yu, Qun and Wang, Baoxun},
  journal={arXiv preprint arXiv:2504.02407},
  year={2025}
}
\appendix
\section{Implementation Details}
\label{sec:implementation}

\paragraph{Architecture.}
\panta{} is built on Ministral-3-8B-Instruct-2512~\cite{ministral3}. Speech inputs are encoded with Whisper-large-v3~\cite{Whisper} encoder part, followed by a GLU adapter that downsamples the frame sequence by a factor of 4. Pictogram inputs are encoded with the Pixtral vision tower, followed by a linear projector and a Perceiver Resampler that produces 4 tokens per pictogram. The pictogram and speech decoders are autoregressive Transformers of 4 and 6 layers, which read the hidden states of the backbone at layers $-4$ and $-6$ respectively. All experiments use the same random seed.

\paragraph{Stage 1: modality alignment.}
Each modality is aligned with a dedicated single-task run in which the backbone is kept frozen. Output tasks (text-to-pictogram and text-to-speech) train only the corresponding decoder. Input tasks (pictogram-to-text and speech-to-text) are trained in two steps: first, only the input adapter is trained (the projector and the Perceiver Resampler for pictograms, the GLU adapter for speech); then, the adapter is trained together with its encoder (the full Pixtral vision tower, or the last 12 Whisper layers) at a lower learning rate, starting from the first step. The speech decoder is first trained on multi-speaker data, then fine-tuned on a single target voice. All runs use AdamW, a linear warmup over 10\% of the steps followed by a cosine decay, and gradient clipping at $1.0$, with data-parallel training on H100 GPUs; we keep the checkpoint with the lowest validation loss. Table~\ref{tab:stage1} gives the selected configurations. The four resulting checkpoints are then merged into a single model, which is the starting point of Stage~2.

\begin{table*}[t]
  \centering
  \small
  \setlength{\tabcolsep}{3.5pt}
  \begin{tabular}{llllcccc}
    \hline
    \textbf{Task} & \textbf{Trained modules} & \textbf{Init.} & \textbf{lr ($\rightarrow$ min)} & $\boldsymbol{\beta_2}$ & \textbf{Steps (warmup)} & \textbf{Batch} & \textbf{GPUs} \\
    \hline
    text$\rightarrow$picto      & pictogram decoder             & backbone & 5e-5 ($\rightarrow$ 5e-7) & 0.999 & 50k (5k)    & 256 & 4 \\
    \hline
    picto$\rightarrow$text (a)  & projector + resampler         & backbone & 2e-5 ($\rightarrow$ 5e-7) & 0.999 & 20k (2k)    & 256 & 4 \\
    picto$\rightarrow$text (b)  & + vision tower                & (a)      & 1e-6 ($\rightarrow$ 1e-7) & 0.999 & 10k (1k)    & 256 & 4 \\
    \hline
    speech$\rightarrow$text (a) & speech adapter                & backbone & 3e-4 ($\rightarrow$ 1e-6) & 0.999 & 30k (1.5k)  & 256 & 8 \\
    speech$\rightarrow$text (b) & + last 12 Whisper layers      & (a)      & 5e-6 ($\rightarrow$ 1e-7) & 0.999 & 13.5k (1k)  & 256 & 8 \\
    \hline
    text$\rightarrow$speech (a) & speech decoder                & backbone & 1e-4 ($\rightarrow$ 1e-6) & 0.95  & 50k (5k)    & 128 & 8 \\
    text$\rightarrow$speech (b) & speech decoder (single voice) & (a)      & 5e-5 ($\rightarrow$ 1e-6) & 0.95  & 1,180 (100) & 32  & 4 \\
    \hline
  \end{tabular}
  \caption{Selected Stage-1 configurations. The backbone is frozen in all runs. (a) and (b) denote the two steps of a task; (b) starts from the checkpoint of (a). Batch: global batch size. All runs use AdamW with $\beta_1 = 0.9$ and a weight decay of $0.01$.}
  \label{tab:stage1}
\end{table*}

\paragraph{Stage 2: multi-task instruction tuning.}
Starting from the merged Stage-1 model, \panta{} is trained on the seven tasks with a batch size of 224. For the three question answering tasks, the loss is the mean of the text, pictogram and speech losses ($\lambda_X = \lambda_P = \lambda_S = 1$ in Equation~\ref{eq:loss_instruct}), and is weighted by $w = 1.5$ relative to the four transcription tasks. The backbone, its language modeling head and the two decoders are trained with separate AdamW optimizers ($\beta_2 = 0.95$, weight decay $0.01$, gradient clipping at $1.0$ per module), with a cosine schedule after 50 warmup steps down to a minimum learning rate of $10^{-7}$. The input encoders (Whisper and Pixtral) are frozen, but the speech and pictogram input adapters are trained with their own learning rates. We found training the adapters in this stage to be essential for speech input. The selected learning rates are $5\times10^{-7}$ for the backbone, $5\times10^{-6}$ for the pictogram decoder, $5\times10^{-5}$ for the speech decoder, $5\times10^{-4}$ for the speech adapter and $5\times10^{-6}$ for the pictogram adapter. Training runs for 850 steps with FSDP2 and bf16 mixed precision (fp32 master weights); the search grids are given in Appendix~\ref{app:grids}.

\paragraph{Stage 3: GRPO post-training.}
The backbone is frozen, and the pictogram and speech decoders are optimized in two separate GRPO runs, with groups of $G = 8$ samples per prompt, a sampling temperature of $1.0$, a clipping parameter $\epsilon = 0.2$ and a KL penalty $\beta$ towards the Stage-2 decoder.

For pictograms, the text answer $X$ is first sampled from the backbone (temperature $0.7$, top-$p$ $0.9$), and the decoder generates up to 50 pictograms. The advantage combines the normalized reconstruction and length rewards as $A = (A_{\text{BT}} + L \cdot A_{\text{len}})/(1 + L)$, i.e.\ $w_{\text{BT}} = 1$ and $w_{\text{len}} = L$ in Equation~\ref{eq:adv}. To prevent reward hacking, a sequence must contain at least one pictogram, the ``question'' pictogram is not allowed, and the length reward is floored: $r_{\text{len}}(P) = -\max\big(|P|,\ 0.4\,|X|_w\big)$, where $|P|$ is the number of generated pictograms (end-of-sequence token excluded, all pictograms counted) and $|X|_w$ the number of whitespace-separated words of $X$, without rounding. Below this floor, shorter sequences receive no additional reward, but no penalty either. For question answering prompts, $X$ is the answer generated by the frozen backbone, not the reference answer. The length reward is normalized within each group, then weighted by $L$. Training uses text-to-pictogram, question answering and speech-to-pictogram prompts, 64 prompts per step, a learning rate of $10^{-5}$ with a cosine decay down to 10\% of the peak, for 2,000 steps. The selected run uses the min reconstruction variant with $\beta = 0.07$ and $L = 0.75$. We report the results of the three reconstruction variants for $\beta \in \{0.05, 0.07, 0.1\}$ and $L \in \{0, 0.5, 0.75, 1\}$ in Section~\ref{sec:res-t2p}.

For speech, the reward combines the negative word error rate of the generated speech transcribed by Whisper-large-v3 (weight $1.0$), the UTMOS naturalness score (weight $0.25$) and the ECAPA speaker similarity to the target voice (weight $0.1$). The decoder generates up to 900 speech tokens, with 16 prompts per step on 8 GPUs, on a mixture of 50\% question answering, 25\% pictogram-to-text and 25\% text-to-speech examples. The learning rate reaches its peak of $2.5\times10^{-6}$ after 50 warmup steps, then follows a cosine decay down to $2.5\times10^{-7}$ over a planned 2,000 steps, with $\beta = 0.02$. We keep the checkpoint at step 750, which has the lowest validation WER of the generated speech (2.04\%).

\section{Hyperparameter Search}
\label{app:grids}
Tables~\ref{tab:grids-stage1}, \ref{tab:grids-stage2} and \ref{tab:grids-stage3} report the search grids of the three training stages; selected values are in bold.

\begin{table*}[!h]
  \centering
  \small
  \begin{tabular}{llccc}
    \hline
    \textbf{Task} & \textbf{lr} & $\boldsymbol{\beta_2}$ & \textbf{Weight decay} & \textbf{Runs} \\
    \hline
    text$\rightarrow$picto      & \{1e-5, 2e-5, \textbf{5e-5}, 1e-4\}$^\dagger$    & \{0.95, \textbf{0.999}\} & \{\textbf{0.01}, 0.1\} & 19 \\
    picto$\rightarrow$text (a)  & \{1e-5, \textbf{2e-5}, 5e-5, 1e-4\}              & \{0.98, \textbf{0.999}\} & \{\textbf{0.01}, 0.1\} & 16 \\
    picto$\rightarrow$text (b)  & \{\textbf{1e-6}, 2e-6, 5e-6, 1e-5, 2e-5\}        & 0.999 & 0.01 & 5 \\
    speech$\rightarrow$text (a) & \{1e-5, 3e-5, 1e-4, \textbf{3e-4}, 1e-3, 3e-3\}  & 0.999 & 0.01 & 6 \\
    speech$\rightarrow$text (b) & \{1e-6, 2e-6, \textbf{5e-6}\}                    & 0.999 & 0.01 & 3 \\
    text$\rightarrow$speech (a) & \{1e-5, 2e-5, 5e-5, \textbf{1e-4}, 5e-4\}        & \{\textbf{0.95}, 0.999\} & 0.01 & 10 \\
    text$\rightarrow$speech (b) & \{5e-6, 1e-5, 2e-5, \textbf{5e-5}, 1e-4\}        & 0.95 & 0.01 & 5 \\
    \hline
  \end{tabular}
  \caption{Stage-1 search grids. $^\dagger$The runs with lr $\in$ \{2e-5, 5e-5\} were extended from 24k to 40k or 50k steps.}
  \label{tab:grids-stage1}
\end{table*}

\begin{table*}[!h]
  \centering
  \small
  \begin{tabular}{llcc}
    \hline
    \textbf{Strategy} & \textbf{Search grid} & \textbf{Runs} & \textbf{Steps} \\
    \hline
    \textsc{Task-Batch}         & lr$_{\text{LLM}}$ \{5e-7, 1e-6, 2e-6, 5e-6\} $\times$ lr$_{\text{dec}}$ \{5e-6, 1e-5, 2e-5\} & 12 & 1,000 \\
    \textsc{Mixed-Batch}        & same grid $\times$ $w$ \{1, 1.5, 3, 6\} & 48 & 1,000 \\
    \textsc{Mixed-Batch-Frozen} & same grid $\times$ $w$ \{1, 1.5, 3, 6\} & 48 & 1,000 \\
    \hline
    \textsc{Mixed-Batch}, $w = \mathbf{1.5}$ & lr$_{\text{LLM}}$ \{2e-7, 3e-7, \textbf{5e-7}\} $\times$ lr$_{\text{speech dec}}$ \{2e-5, \textbf{5e-5}\}; lr$_{\text{picto dec}}$ = \textbf{5e-6} & 6 & 850 \\
    \quad + input adapters, shared lr    & lr$_{\text{adapt}}$ \{1e-6, 5e-6, 1e-5, 5e-5\} & 4 & 850 \\
    \quad + input adapters, separate lrs & lr$_{\text{speech adapt}}$ \{5e-5, 1e-4, 2e-4, \textbf{5e-4}, 1e-3\}; lr$_{\text{picto adapt}}$ = \textbf{5e-6} & 5 & 850 \\
    \hline
  \end{tabular}
  \caption{Stage-2 search grids. The last three rows successively refine the best \textsc{Mixed-Batch} configuration: learning rates of the LLM and decoders, then training of the speech and pictogram input adapters, which are frozen in all other rows. The speech and pictogram encoders stay frozen throughout. Selected values are in bold.}
  \label{tab:grids-stage2}
\end{table*}

\begin{table*}[!h]
  \centering
  \small
  \begin{tabular}{llcc}
    \hline
    \textbf{Decoder} & \textbf{Search grid} & \textbf{Runs} & \textbf{Steps} \\
    \hline
    Pictograms & reconstruction \{vis, gloss, \textbf{min}\} $\times$ $\beta$ \{0.05, \textbf{0.07}, 0.1\} $\times$ $L$ \{0, 0.5, \textbf{0.75}, 1\} & 36 & 2,000 \\
    Speech     & lr \{\textbf{2.5e-6}, 5e-6\} $\times$ UTMOS weight \{\textbf{0.25}, 0.5\}; $\beta = \mathbf{0.02}$ & 4 & 2,000$^\ddagger$ \\
    \hline
  \end{tabular}
  \caption{Stage-3 (GRPO) search grids; selected values are in bold. $^\ddagger$Planned number of steps; the selected speech checkpoint is taken at step 750, which has the lowest validation WER.}
  \label{tab:grids-stage3}
\end{table*}

\section{Data Processing Details}
\label{app:data}

\subsection{Text-Pictogram Data}
Once collected, the raw text data was processed through a standardized pipeline designed to ensure linguistic quality and stylistic consistency across sources:
\begin{enumerate}
    \item \textbf{Translation}: non-French content was automatically translated into French with the neural machine translation model \textit{facebook/nllb-200-distilled-600M}~\cite{nllb}.
    \item \textbf{Sentence segmentation}: the text was split into individual sentences with \textit{Stanza}~\cite{stanza}, a robust multilingual NLP toolkit.
    \item \textbf{Rule-based cleaning}: each sentence was cleaned with regular expressions to remove noise such as special characters, malformed punctuation, or formatting artifacts inherited from web scraping.
    \item \textbf{Deduplication}: near-duplicate sentences were removed greedily, based on the cosine similarity between their embeddings computed with \textit{sentence-transformers/paraphrase-multilingual-MiniLM-L12-v2}~\cite{model-dedup} with threshold of 0.9.
    \item \textbf{Semantic filtering}: \textit{Qwen3-32B}~\cite{qwen3} was used as a judge to assess each sentence and discard those that were too complex, ambiguous, or otherwise unsuitable for pictogram-based representation.
\end{enumerate}

\subsection{Text-Speech Data}
Once collected, the raw audio was processed through a common pipeline:
\begin{enumerate}
    \item \textbf{Voice activity detection}: raw recordings are segmented into short chunks with \textit{Silero VAD}~\cite{Silero}.
    \item \textbf{Speaker diarization}: each chunk is further processed with \textit{pyannote}~\cite{Pyannote} so that every segment contains a single speaker.
    \item \textbf{Duration bounding}: segments shorter than 0.3\,s are discarded. Segments longer than 20\,s are split at the lowest-energy point between 15 and 20\,s, so that the cut falls in a silence rather than mid-utterance; the operation is repeated until all segments are under 20\,s.
    \item \textbf{Transcription}: each segment is transcribed by two independent systems, \textit{openai/whisper-large-v3-turbo}~\cite{Whisper} and \textit{Canary-1b-v2}~\cite{canary}. Canary was selected for its favorable accuracy/speed trade-off, being among the top-ranked systems on the Open ASR Leaderboard\footnote{\url{https://huggingface.co/spaces/hf-audio/open_asr_leaderboard}, accessed in July 2026.} while achieving the highest inference throughput. Whisper was selected as it has already been used to transcribe hundreds of hours of French audio~\cite{pelloin2026data}.
    \item \textbf{Consistency filtering}: as no ground-truth transcription is available, the disagreement between the two systems is used as a quality proxy. Taking the Canary output as reference and the Whisper output as hypothesis, we retain only segments whose word error rate (WER) is below 5\%. We assume that a disagreement between two strong ASR systems indicates a degraded or noisy signal. 
    \item \textbf{Music detection}: segments containing music are identified with \textit{ina-foss/ssl-music-detection-music2vec}~\cite{pantagruel}.
\end{enumerate}

The segments are then filtered according to the target task:
\begin{itemize}
    \item \textbf{Speech-to-text}: we keep segments between 0.3 and 20\,s with a WER below 5\%, a speaking rate between 5 and 25 characters per second, and no detected hallucination. Segments containing music are kept, as they help robustness to background noise.
    \item \textbf{Text-to-speech}: since speech synthesis requires cleaner audio, we keep segments between 1 and 20\,s with a WER below 5\%, a speaking rate between 8 and 20 characters per second, no music and no detected hallucination. We additionally score signal quality with \textit{Audiobox-Aesthetics}~\cite{audiobox-aesthetics} and keep only segments with a Production Quality (PQ) of at least 6.5.
\end{itemize}
The minimum speaking rate is only applied to segments of at least 2\,s.

\begin{table*}[!h]
\centering
\resizebox{\textwidth}{!}{%
\begin{tabular}{lrrrrr}
\hline
& & \multicolumn{2}{c}{\textbf{Speech-to-text}} & \multicolumn{2}{c}{\textbf{Text-to-speech}} \\
\cmidrule(lr){3-4}\cmidrule(lr){5-6}
\textbf{Dataset} & \textbf{Total (kh)} & \textbf{Filtered (kh)} & \textbf{\#Segments} & \textbf{Filtered (kh)} & \textbf{\#Segments} \\
\hline
MLS~\cite{MLS}             & 0.99  & 0.62  & 162\,235    & 0.52 & 134\,758 \\
EPAC~\cite{epac}           & 1.40  & 0.88  & 338\,786    & 0.33 & 123\,274 \\
Audiocite~\cite{audiocite} & 5.74  & 3.02  & 763\,846    & 2.52 & 622\,410 \\
YODAS2~\cite{yodas}        & 17.75 & 7.67  & 2\,200\,810 & 2.82 & 735\,287 \\
\hline
\textbf{Total}             & 25.88 & 12.20 & 3\,465\,677 & 6.19 & 1\,615\,729 \\
\hline
\end{tabular}%
}
\caption{Statistics of the speech data, before and after task-specific filtering. Durations are given in thousands of hours (kh).}
\label{tab:data-speech}
\end{table*}

\section{Model Components}
\label{app:components}
Table~\ref{tab:components} lists the components of \panta{} and their number of parameters.

\begin{table*}[!h]
  \centering
  \small
  \begin{tabular}{lp{5.5cm}p{3.8cm}r}
    \hline
    \textbf{Component} & \textbf{Description} & \textbf{Model} & \textbf{Parameters} \\
    \hline
    \multicolumn{4}{l}{\textit{Input encoders}} \\
    Speech encoder
      & Extracts high-level representations from speech inputs.
      & Whisper encoder~\cite{Whisper}
      & 636.97M \\
    Image encoder
      & Encodes each pictogram image into a sequence of patch embeddings.
      & Pixtral~\cite{ministral3}
      & 403.31M \\
    Speech adapter
      & Downsamples the speech representations in time (strided convolution with GLU) and projects them into the embedding space of the backbone.
      & --
      & 20.99M \\
    Pictogram adapter
      & Merges neighbouring patches and projects the patch embeddings into the embedding space of the backbone.
      & --
      & 25.17M \\
    Perceiver Resampler
      & Compresses the patch embeddings of each pictogram into $K{=}4$ tokens.
      & Perceiver Resampler~\cite{flamingo}
      & 134.26M \\
    \hline
    \multicolumn{4}{l}{\textit{Backbone}} \\
    Multimodal LLM
      & Causal decoder that processes the text, speech and pictogram tokens and generates text.
      & Ministral-3-8B-Instruct-2512~\cite{ministral3}
      & 8{,}489.55M \\
    \hline
    \multicolumn{4}{l}{\textit{Output decoders}} \\
    Pictogram decoder
      & Generates pictogram sequences autoregressively from the hidden states of the backbone (layer $-4$).
      & Initialized from the LLM weights
      & 928.53M \\
    Audio decoder
      & Generates discrete audio tokens autoregressively from the hidden states of the backbone (layer $-6$).
      & Initialized from the LLM weights
      & 1{,}359.04M \\
    Audio codec
      & Converts the discrete audio tokens back into a waveform.
      & BiCodec (decoder)~\cite{sparktts}
      & 92M \\
    \hline
  \end{tabular}
  \caption{\label{tab:components}
    Core components of the proposed multimodal architecture, with their parameter counts.}
\end{table*}

\end{document}